\documentclass{article} 
\usepackage{iclr2027_conference,times}
\usepackage{booktabs}

\usepackage{wrapfig} 
\usepackage{lipsum}

\usepackage{tabularx}
\usepackage{array}
\usepackage{multirow}
\usepackage[table]{xcolor}

\definecolor{lightred}{RGB}{255,200,200}
\definecolor{lightorange}{RGB}{255,216,180}
\definecolor{lightyellow}{RGB}{255,255,200}
\usepackage{colortbl}     
\usepackage{amssymb}

\usepackage[most]{tcolorbox}

\definecolor{suppbg}{RGB}{245,247,249}
\definecolor{suppborder}{RGB}{225,229,234}

\usepackage{algorithm}
\usepackage{algpseudocode}

\usepackage[most]{tcolorbox}
\definecolor{suppbg}{RGB}{247,249,252}
\definecolor{suppborder}{RGB}{180,190,205}

\usepackage{amsthm}

\usepackage{centernot}

\usepackage{booktabs,xcolor,pifont}

\usepackage{enumitem}
\usepackage{multirow}

\usepackage{amsmath,amsfonts,bm}

\def\eqref#1{equation~\ref{#1}}

\def\1{\bm{1}}

\DeclareMathAlphabet{\mathsfit}{\encodingdefault}{\sfdefault}{m}{sl}
\SetMathAlphabet{\mathsfit}{bold}{\encodingdefault}{\sfdefault}{bx}{n}

\usepackage[table]{xcolor}
\usepackage{booktabs}

\definecolor{bestgreen}{RGB}{114,236,79}
\definecolor{lightgreen}{RGB}{207,243,197}
\usepackage{graphicx}
\definecolor{BestRed}{RGB}{248,190,190}
\definecolor{SecondOrange}{RGB}{251,211,170}
\definecolor{ThirdYellow}{RGB}{255,239,170}

\usepackage{algorithm}
\usepackage{algpseudocode}

\usepackage{hyperref}
\usepackage{url}
\usepackage[table]{xcolor}
\usepackage{graphicx}
\usepackage{float}      
\usepackage{caption}
\usepackage{amsthm}

\usepackage{pifont}

\title{SpecGS: Frequency–Spatial Support Coupled Gaussian Splatting for
Memory-Efficient Large-Scale Scene Reconstruction}

\author{
\textbf{Changbai Li\textsuperscript{1}\thanks{Equal contribution.}},
\textbf{Shuo Yang\textsuperscript{2}\footnotemark[1]},
\textbf{Huobin Tan\textsuperscript{1,4}\thanks{Corresponding author:
\texttt{thbin@buaa.edu.cn}}}, 
\textbf{Linlin Yang\textsuperscript{6}},
\textbf{Kaiyao Zhu\textsuperscript{1}},
\textbf{Tongfei Chen\textsuperscript{3}}, \\
\textbf{Shuwei Shao\textsuperscript{7}},
\textbf{Sheng Xu\textsuperscript{6}},
\textbf{Baochang Zhang\textsuperscript{3,5}} \\
\\
\textsuperscript{1}Hangzhou International Innovation Institute,
Beihang University \\
\textsuperscript{2}School of Electronic Information Engineering,
Beihang University \\
\textsuperscript{3}Institute of Artificial Intelligence,
Beihang University \\
\textsuperscript{4}School of Software,
Beihang University \\
\textsuperscript{5}Beihang University Hangzhou Innovation Research Institute,
Beihang University \\
\textsuperscript{6}State Key Laboratory of Media Convergence and Communication, 
Communication University of China \\
\textsuperscript{7}Control Science and Engineering,
Shandong University
}

\iclrfinalcopy 
\begin{document}

\maketitle

\begin{figure}[!h]
    \centering
    \includegraphics[width=\linewidth]{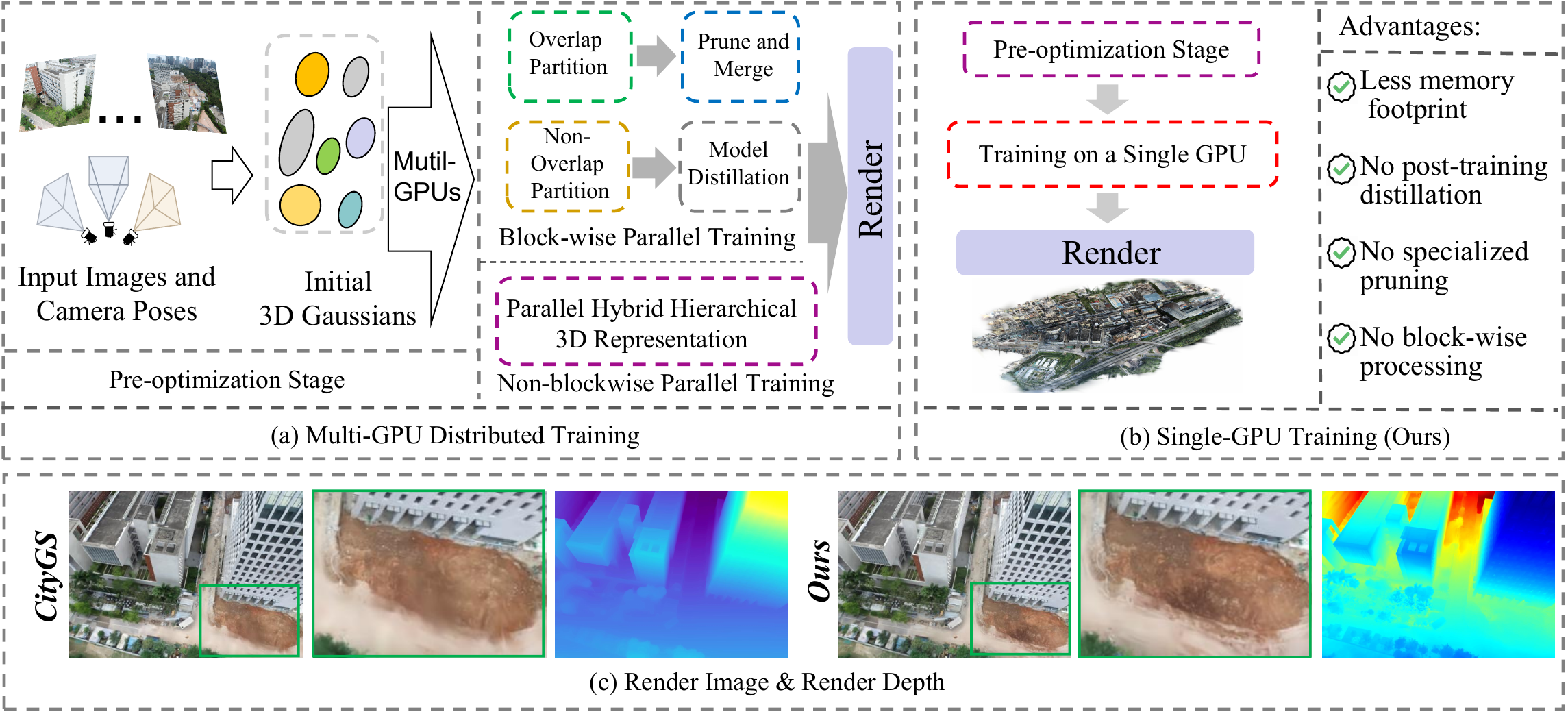} 

    \vspace{-1em}
    \caption{(a) Existing city-scale 3D modeling methods rely on multi-GPU parallelization, including overlapping partitioning (causing merging artifacts), distributed training with distillation (introducing extra cost), and parallel hierarchical representations with batch rendering (still multi-GPU dependent). All are limited by single-GPU memory. (b) In contrast, our method follows the standard 3DGS pipeline without additional components and runs on a single consumer-grade GPU for large-scale urban reconstruction. (c) Compared with CityGS~\citep{citygsv1}, our method produces sharper high-frequency details in both rendered images and depth maps.}
    \label{fig:head}
    \vspace{-1em}
\end{figure}

\begin{abstract}
Despite the success of 3D Gaussian Splatting (3DGS) in real-time rendering, reconstructing large-scale urban scenes remains challenging. Due to the inherent low-pass nature of Gaussian primitives, capturing high-frequency details (e.g., sharp edges and intricate textures) typically requires excessive primitive densification. Consequently, many existing methods rely on multi-GPU training or scene partitioning to scale reconstruction. We propose SpecGS, a 3DGS framework that improves scalability through frequency-guided Gaussian adaptation. SpecGS estimates Gaussian-level high-frequency evidence from image-space frequency responses and couples it with spatial-support regulation and densification prioritization, enabling representation capacity to be preferentially allocated to regions requiring fine-detail reconstruction. Moreover, to ensure stable optimization at scale, we introduce a three-stage optimization strategy with an Adaptive Convergence Trigger (ACT) that automatically schedules coarse-to-fine resolution progression based on optimization saturation. At the final stage, Difference-of-Gaussian (DoG) supervision further emphasizes high-frequency reconstruction while providing the frequency evidence used for Gaussian adaptation. Experiments on multiple urban datasets demonstrate that SpecGS achieves a favorable quality--efficiency trade-off with significantly fewer primitives and reduced memory consumption, enabling practical city-scale reconstruction on a single GPU. Our project page is available at \url{https://cypressli01.github.io/SpecGS/}.
\end{abstract}

\section{Introduction}
\label{sec:intro}

3D Gaussian Splatting (3DGS)~\citep{3dGaussian} employs anisotropic Gaussian primitives together with an efficient rasterization pipeline to enable fast training and high-quality novel view synthesis.
Despite its success, extending 3DGS to large-scale urban environments remains challenging. A Gaussian primitive has a low-pass spectral response, so a broad spatial footprint can attenuate high-frequency appearance details~\citep{ges}. Urban scenes contain abundant high-frequency structures, including sharp geometric edges, intricate textures, and repetitive structural patterns~\citep{lin2024vastgaussian}.
Capturing these details often requires a higher density of primitives, while modeling complex view-dependent appearance may require higher-order spherical harmonics (SH)~\citep{citygsv2,mip,2dgaussian}. In large scenes, dense reconstruction can require tens of millions of Gaussians, substantially increasing GPU memory consumption.
Recent studies address this challenge through spatial partitioning, multi-resolution tiling~\citep{HRGS}, or multi-GPU parallelization~\citep{citygs-x,citygsv1}. These approaches improve scalability by distributing computation. A complementary question is how to allocate Gaussian primitives within a scene whose level of detail varies spatially.

To address this question, we propose SpecGS, a 3D Gaussian Splatting framework that allocates representation capacity according to local high-frequency demand. Consider a smooth wall adjacent to a narrow window frame. A broad Gaussian can efficiently cover part of the wall, yet the same footprint may blur the boundary of the frame. Limiting expansion near the boundary can help preserve local contrast, but a single Gaussian may still be insufficient to represent both sides of the edge.
This motivates jointly regulating the spatial support of existing Gaussians and deciding where to introduce additional primitives.
Specifically, SpecGS weights local image responses by each Gaussian's rendering contribution and accumulates these observations across views to estimate a frequency score for each Gaussian. A higher score increases the penalty for scale multipliers above one and lowers the gradient threshold for densification. In regions with weak frequency responses, the threshold stays close to the standard 3DGS value.
This shared score coordinates both decisions while preserving the standard 3DGS rasterization pipeline. SpecGS supports single-GPU urban reconstruction without scene partitioning (see Fig.~\ref{fig:head}) and uses substantially fewer Gaussians than standard 3DGS across the evaluated urban scenes (see Tab.~\ref{tab:large_scene_modeling_horizontal}).

\begin{figure*}[t]
  \centering

  \includegraphics[width=1.0\textwidth]{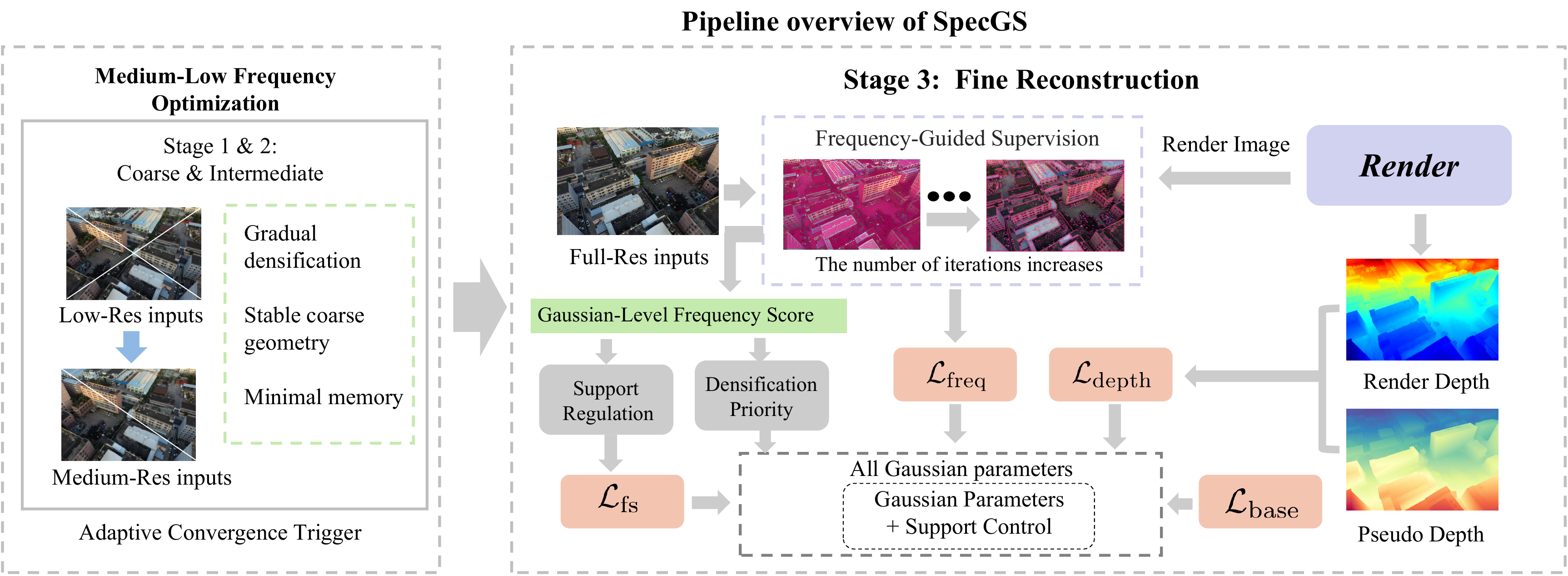}  
  \vspace{-1em}
\caption{
Overview of SpecGS.
Stages I and II progressively establish a stable geometric scaffold under
ACT.
At Stage III, DoG-based high-frequency evidence is aggregated into a
Gaussian-level frequency score $f_k$, which conditions spatial-support
regularization and densification priority while also supporting
frequency-aware reconstruction supervision.
ACT determines when to refine, whereas $f_k$ guides where representation
capacity is preferentially allocated.
}

  \label{fig:pipeline}
\end{figure*}

To stabilize optimization under frequency-guided spatial adaptation, we introduce a three-stage coarse-to-fine training strategy with an Adaptive Convergence Trigger (ACT). As illustrated in Fig.~\ref{fig:pipeline}, the first two stages optimize scene structure at coarse and intermediate resolutions, while the third stage performs full-resolution frequency-guided refinement.
Lower-resolution training acts as an implicit low-pass constraint, emphasizing coarse structures early in optimization. However, downsampling can also attenuate narrow edges and fine textures, making them less informative for deciding where to allocate additional primitives. We therefore activate frequency guidance at full resolution.
ACT advances the rendering resolution when the relative improvement in training loss indicates saturation or when the current stage reaches its iteration limit.
In the third stage, SpecGS aggregates Difference-of-Gaussians (DoG)~\citep{DoG} responses into Gaussian-level scores for support regularization and densification. The same image-space responses also weight the reconstruction loss. In this way, ACT determines \emph{when} fine-scale refinement begins, while frequency evidence guides \emph{where} to allocate additional representation capacity.

Our contributions are summarized as follows:
\begin{itemize}
    \item We propose \textbf{SpecGS}, a frequency-guided Gaussian splatting framework that uses a shared Gaussian-level frequency score to jointly regulate spatial support and densification priority in large-scale scenes.

    \item We introduce a three-stage optimization strategy with an \textbf{Adaptive Convergence Trigger (ACT)} that schedules resolution changes based on optimization progress, allowing coarse structures to emerge before full-resolution frequency-guided refinement.

    \item We demonstrate on large-scale urban datasets that SpecGS achieves competitive rendering quality with substantially fewer primitives and lower memory consumption than standard 3DGS, enabling practical city-scale reconstruction on a single GPU.
\end{itemize}

\section{Related Works}
\vspace{-0.3em}

\noindent\textbf{Novel View Synthesis.}
Novel view synthesis generates photorealistic images from unseen viewpoints by learning a coherent 3D scene representation from input images~\citep{surf3r,mipnerf,PGSR,UrbanGS,TimingGS,effgs}. Early volumetric methods such as Soft3D~\citep{penner2017soft} were computationally expensive. The advent of Neural Radiance Fields (NeRF)~\citep{Nerf} transformed the field by proposing a continuous volumetric scene representation trained through differentiable rendering. Its follow-up works~\citep{mipnerf, hash, fridovich2022plenoxels} further enhanced both reconstruction quality and computational efficiency. Recently, a significant breakthrough was introduced by 3D Gaussian Splatting (3DGS)~\citep{3dGaussian}, which achieves real-time rendering through the use of explicit 3D Gaussians. Recent studies have advanced 3DGS primarily along two main directions: rendering quality—e.g., alias‑free multi‑scale rendering with Mip‑splatting~\citep{mipsplatting} and memory‑efficient hierarchical reconstruction with HRGS~\citep{HRGS}; and computational efficiency—e.g., kernel‑level acceleration and reduced memory usage in FlashGS~\citep{Flash}. {
Frequency-aware methods also improve Gaussian optimization:
FreGS~\citep{FreGS} uses progressive frequency regularization
to guide coarse-to-fine refinement, while FDS-GS~\citep{FDSGS}
couples scale and density through reparameterization and
frequency-aware density control.
SpecGS uses Gaussian-level frequency evidence to jointly
condition spatial-support regularization and densification priority.
}Together, these developments extend 3DGS to large‑scale, high‑resolution settings.

\noindent\textbf{Large-Scale Scene Reconstruction.}
Reconstructing large-scale scenes presents challenges in efficiency, memory, and geometric consistency. Early NeRF-based methods such as Block-NeRF~\citep{block-nerf} and Mega-NeRF~\citep{Mega-NeRF} partition scenes for parallel training, while 3DGS-based approaches further improve efficiency through explicit primitives~\citep{3dGaussian}. Recent methods mainly rely on system-level strategies, including block-wise training~\citep{lin2024vastgaussian}, divide-and-conquer with LoD rendering~\citep{citygsv1}, post-processing~\citep{lightgaussian}, distributed optimization~\citep{dogaussian}, and parallel hybrid hierarchies~\citep{citygs-x}. However, CityGS-v2~\citep{citygsv2} reduces computational overhead at the cost of reconstruction quality, while MixGS~\citep{mixgs} supports single-GPU training but still requires more than 10 hours of optimization on large-scale scenes.
Unlike these approaches, SpecGS addresses scalability through frequency-guided Gaussian adaptation, using local high-frequency evidence to regulate spatial support and prioritize densification. This enables single-GPU, partition-free reconstruction on mainstream urban datasets~\citep{urbanscene,mill,GauU-scene} without relying on block-wise decomposition or excessive primitive densification.

\begin{figure*}[t]
  \centering
  \includegraphics[width=1.0\textwidth]{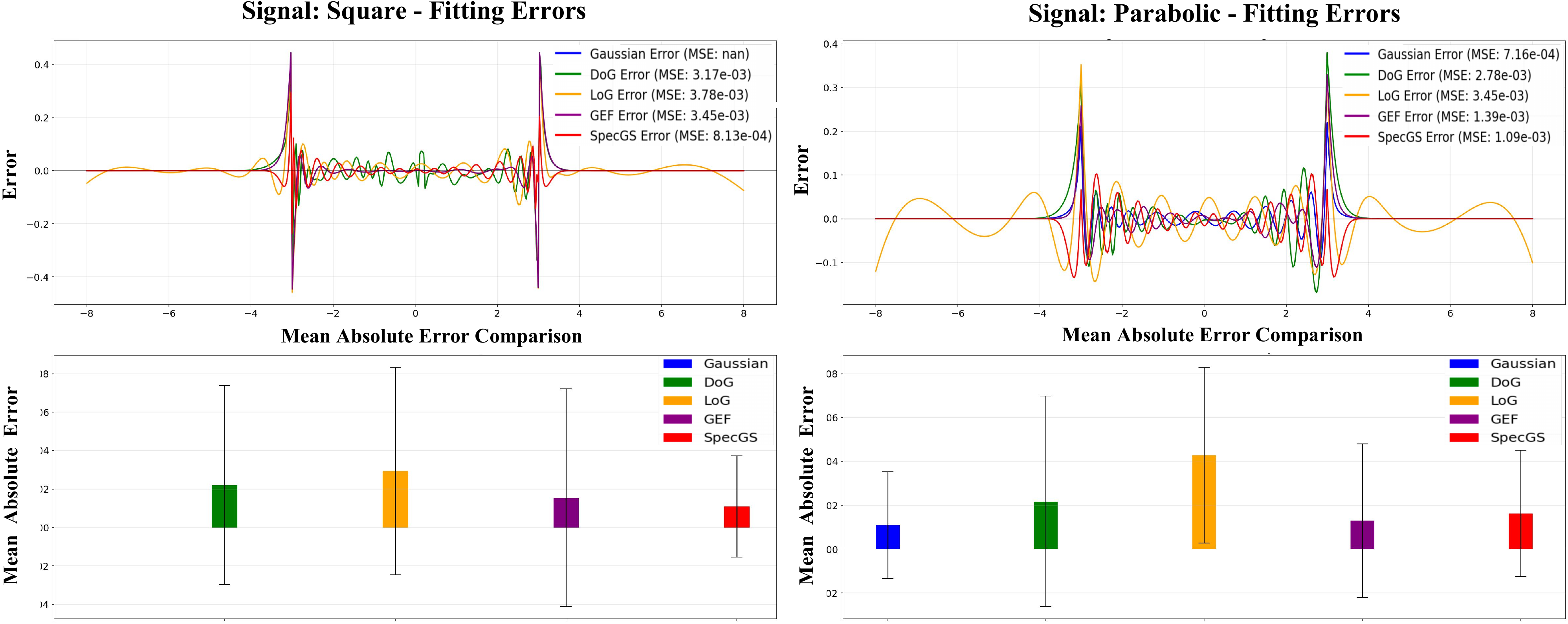}  
    \caption{
    Numerical simulation results of different mixture-based representations are presented, demonstrating fitting performance on both high-frequency (Square) and low-frequency (Parabolic) signals via Mean Absolute Error (MAE) comparisons; NaN indicates fitting failure. Additional signal comparisons are provided in the supplementary material (See Fig.~\ref{fig:sup_signal}).
    }
  \label{fig:diff-signal}
\end{figure*}

\begin{table*}[htbp] 
\centering
\caption{Quantitative comparisons on the Mill19~\citep{mill} and UrbanScene3D~\citep{urbanscene} datasets for novel view synthesis. $\uparrow$ indicates higher is better, while $\downarrow$ indicates lower is better. The top three results are highlighted with red, orange, and yellow backgrounds, respectively. $^{\dagger}$ denotes results obtained without the decoupled appearance encoding.}
\resizebox{\textwidth}{!}{
\setlength{\tabcolsep}{3pt}
\begin{tabular}{l*{12}{c}}
\toprule
& \multicolumn{3}{c}{Building} & \multicolumn{3}{c}{Rubble} & \multicolumn{3}{c}{Residence} & \multicolumn{3}{c}{Sci-Art} \\
\cmidrule(lr){2-4} \cmidrule(lr){5-7} \cmidrule(lr){8-10} \cmidrule(lr){11-13}
& SSIM $\uparrow$ & PSNR $\uparrow$ & LPIPS $\downarrow$ & SSIM $\uparrow$ & PSNR $\uparrow$ & LPIPS $\downarrow$ & SSIM $\uparrow$ & PSNR $\uparrow$ & LPIPS $\downarrow$ & SSIM $\uparrow$ & PSNR $\uparrow$ & LPIPS $\downarrow$ \\
\midrule

VastGaussian $^{\dagger}$ & 0.728 & 21.80 & 0.225 & 0.742 & 25.20 & 0.264 & 0.699 & 21.01 & 0.261 & 0.761 & \cellcolor{lightyellow}22.64 & 0.261 \\
3DGS & 0.738 & \cellcolor{lightyellow}22.53 & \cellcolor{lightyellow}0.214 & 0.725 & 25.51 & 0.316 & 0.745 & \cellcolor{lightorange}22.36 & 0.247 & 0.791 & \cellcolor{lightorange}24.13 & 0.262 \\
DoGaussian & 0.759 & \cellcolor{lightorange}22.73 & \cellcolor{lightred}0.204 & 0.765 & \cellcolor{lightorange}25.78 & 0.257 & 0.740 & 21.94 & 0.244 & 0.804 & \cellcolor{lightred}24.42 & \cellcolor{lightyellow}0.219 \\
CityGaussian & \cellcolor{lightyellow}0.778 & 21.55 & 0.246 & \cellcolor{lightorange}0.813 & \cellcolor{lightyellow}25.77 & \cellcolor{lightorange}0.228 & \cellcolor{lightorange}0.813 & \cellcolor{lightyellow}22.00 & \cellcolor{lightyellow}0.211 & \cellcolor{lightorange}0.837 & 21.39 & 0.230 \\
CityGS-X & \cellcolor{lightorange}0.781 & 22.01 & 0.251 & \cellcolor{lightred}0.814 & 25.69 & \cellcolor{lightyellow}0.236 & \cellcolor{lightyellow}0.789 & 21.98 & \cellcolor{lightorange}0.205 & \cellcolor{lightred}0.842 & 22.21 & \cellcolor{lightorange}0.215 \\
PGSR & 0.480 & 16.12 & 0.573 & 0.728 & 23.09 & 0.334 & 0.746 & 20.57 & 0.289 & 0.799 & 19.72 & 0.275 \\
CityGaussianV2 & 0.650 & 19.07 & 0.397 & 0.720 & 23.75 & 0.322 & 0.769 & 21.15 & 0.234 & 0.810 & 20.66 & 0.266 \\
Ours & \cellcolor{lightred}0.804 & \cellcolor{lightred}22.84 & \cellcolor{lightorange}0.210 & \cellcolor{lightyellow}0.801 & \cellcolor{lightred}25.85 & \cellcolor{lightred}0.210 & \cellcolor{lightred}0.825 & \cellcolor{lightred}22.51 & \cellcolor{lightred}0.205 & \cellcolor{lightyellow}0.815 & 22.62 & \cellcolor{lightred}0.208 \\
\bottomrule
\end{tabular}
}
\label{tab:vsrenders}
\end{table*}

\begin{figure*}[t]
  \centering
  \includegraphics[width=1.0\textwidth]{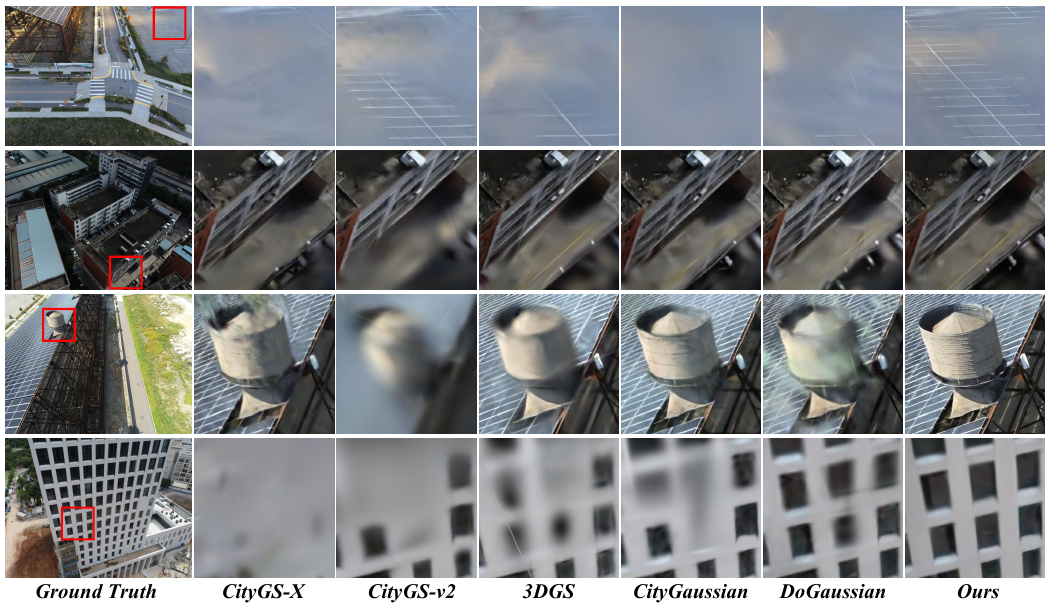}
  \caption{
  Qualitative comparison with existing methods on Mill-19~\citep{mill}
  and UrbanScene3D~\citep{urbanscene}.
  }
  \label{fig:rendervs}
\end{figure*}

\section{Methods}
\vspace{-0.3em}
\label{sec:method_overview}

SpecGS follows a progressive three-stage optimization pipeline
(Fig.~\ref{fig:pipeline}) for memory-efficient large-scale scene reconstruction.
Stages I and II optimize standard 3D Gaussians at progressively higher
resolutions to establish a stable geometric scaffold, while an Adaptive
Convergence Trigger (ACT) determines when the optimization should advance.
At Stage III, SpecGS activates frequency-guided refinement.
We aggregate image-space high-frequency evidence for each visible
Gaussian into a score $f_k$. This score jointly guides the spatial
support of existing Gaussians and the allocation of additional primitives.

\subsection{Preliminary}
\vspace{-0.3em}
\label{sec:prelim}

We briefly review 3D Gaussian Splatting (3DGS)~\citep{3dGaussian}.
A scene is represented by a set of Gaussian primitives
$\mathcal{G}=\{G_k\}_{k=1}^{K}$, where $K$ denotes the number of Gaussians.
Each primitive $G_k$ is parameterized by a 3D center
$\mathbf{p}_k\in\mathbb{R}^3$, opacity $\alpha_k\in[0,1]$,
positive scaling vector $\boldsymbol{\sigma}_k\in\mathbb{R}_{>0}^3$,
rotation $\mathbf{R}_k\in\mathrm{SO}(3)$, and spherical-harmonic (SH)
coefficients $\mathbf{c}^{\mathrm{SH}}_k$.
The SH coefficients produce a view-dependent RGB color $\mathbf{c}_k$
under the current viewing direction.
The covariance of $G_k$ is
\begin{equation}
    \Sigma_k
    =
    \mathbf{R}_k
    \mathbf{S}_k
    \mathbf{S}_k^{\top}
    \mathbf{R}_k^{\top},
    \qquad
    \mathbf{S}_k
    =
    \mathrm{diag}(\boldsymbol{\sigma}_k).
    \label{eq:cov_3dgs}
\end{equation}

During rendering, projected Gaussians are composited in front-to-back order.
For pixel $\mathbf{u}$, let
$a_k(\mathbf{u})=\alpha_k\mathcal{G}^{2D}_k(\mathbf{u})$
denote the effective pixel-wise opacity contribution of Gaussian $G_k$,
where $\mathcal{G}^{2D}_k(\mathbf{u})$ is its projected 2D Gaussian response.
The rendered color is
\begin{equation}
    \hat{\mathbf C}(\mathbf{u})
    =
    \sum_{k\in\mathcal D(\mathbf{u})}
    \mathbf c_k\,a_k(\mathbf{u})
    \prod_{j<k}\left(1-a_j(\mathbf{u})\right),
    \label{eq:alpha_blend}
\end{equation}
where $\mathcal D(\mathbf{u})$ denotes the depth-ordered set of Gaussians
contributing to pixel $\mathbf{u}$. The product gives the transmittance
of all Gaussians in front of $G_k$ at that pixel.

\subsection{Frequency--Spatial Support Adaptation}
\vspace{-0.3em}
\label{sec:freq_spatial}

\paragraph{Design Motivation.}
To see how spatial support affects detail, consider a one-dimensional
profile along a principal axis of a projected Gaussian. Let $r$ be
its standard deviation in pixels. At spatial frequency $\nu$ (cycles
per pixel), its Fourier magnitude relative to the zero-frequency
component is
\[
    G_r(x)=\exp\!\left(-\frac{x^2}{2r^2}\right),
    \qquad
    \frac{|\widehat G_r(\nu)|}{|\widehat G_r(0)|}
    =\exp\!\left(-2\pi^2r^2\nu^2\right).
\]
Increasing $r$ attenuates high frequencies more strongly than low
frequencies. A broad footprint can therefore cover a smooth wall
efficiently, yet blur a narrow window frame. A smaller footprint
preserves more of the response at high frequencies but covers less
of the image. We use a shared score $f_k$ to discourage expansion
where fine detail is present and to make additional Gaussians easier
to allocate there. The score estimates local detail from image
contrast across views, without requiring an explicit estimate of $\nu$.

\paragraph{Gaussian-Level Frequency Evidence.}
At iteration $t$ in Stage~III, let $v$ denote the current view and
$u$ a pixel. We extract local detail from the ground-truth image
$\mathbf I_v$ using a Difference-of-Gaussians (DoG) response.
For RGB channel $c$, let $I_{v,c}$ denote its intensity image. We average
the absolute responses across channels and normalize within each view:
\begin{equation}
    \begin{aligned}
    D_v(u)
    &= \frac{1}{3}\sum_{c=1}^{3}
    \left|\bigl[(\mathcal K_{\kappa_1}-\mathcal K_{\kappa_2})
    * I_{v,c}\bigr](u)\right|,\\
    \mathcal M_v(u)
    &=\frac{D_v(u)}{\max_{u'}D_v(u')+\epsilon}.
    \end{aligned}
    \label{eq:dog_mask}
\end{equation}
Here $\mathcal K_\kappa$ is a Gaussian kernel of standard deviation
$\kappa$, $\kappa_2=2\kappa_1$, and $\epsilon>0$ ensures numerical
stability. The map $\mathcal M_v$ emphasizes edges and textures at
the current filter scale. As the normalized Stage~III progress
$t_{\mathrm{prog}}$ increases from zero to one, $\kappa_1$ increases
until the midpoint and then decreases, covering a range of detail scales.

For each visible Gaussian $G_k$, we aggregate this image-space evidence
according to its rendering contribution:
\begin{equation}
    \hat f_{k,v}^{(t)}
    =
    \frac{
    \sum_u
    \operatorname{sg}\!\left(w_{k,u,v}^{(t)}\right)
    \mathcal M_v(u)
    }{
    \sum_u
    \operatorname{sg}\!\left(w_{k,u,v}^{(t)}\right)
    +\epsilon
    },
    \label{eq:freq_score_view}
\end{equation}
where $w_{k,u,v}^{(t)}=a_k(u)\prod_{j<k}(1-a_j(u))$ is the
coefficient of $\mathbf c_k$ in Eq.~\eqref{eq:alpha_blend}, and
$\operatorname{sg}(\cdot)$ denotes the stop-gradient operator.
This weighting accounts for occlusion, while normalization by total
contribution prevents a large projected footprint alone from yielding
a high score. To reduce sensitivity to individual views, we update
the score of each contributing Gaussian using an exponential moving
average (EMA):
\begin{equation}
    f_k^{(t)}
    =
    (1-\rho_f)f_k^{(t-1)}
    +
    \rho_f \hat f_{k,v}^{(t)},
    \label{eq:freq_score_ema}
\end{equation}
where $\rho_f\in(0,1]$ is the EMA update rate. Unobserved Gaussians
retain their previous scores. With zero initialization, the normalized
observations and the EMA keep $f_k$ in $[0,1]$. We treat $f_k$ as
a training statistic and hold it fixed during backpropagation.

\paragraph{Frequency--Spatial Support Coupling.}
To explicitly regulate the effective spatial extent of each Gaussian,
we introduce a bounded support-control variable $s_k$:
\begin{equation}
    \tilde{\boldsymbol{\sigma}}_k
    =
    s_k\boldsymbol{\sigma}_k,
    \qquad
    s_k
    =
    2\,\operatorname{sigmoid}(\gamma\beta_k),
    \label{eq:support_scale}
\end{equation}
where $\beta_k$ is an optimizable latent variable and $\gamma>0$ controls
the activation slope. Initializing $\beta_k=0$ gives $s_k=1$, so
activating the multiplier preserves the scales learned in Stages~I
and~II. The corresponding effective covariance is
\begin{equation}
    \tilde{\Sigma}_k
    =
    \mathbf R_k
    \tilde{\mathbf S}_k
    \tilde{\mathbf S}_k^{\top}
    \mathbf R_k^{\top}
    =s_k^2\Sigma_k,
    \qquad
    \tilde{\mathbf S}_k
    =
    \mathrm{diag}(\tilde{\boldsymbol{\sigma}}_k).
    \label{eq:effective_cov}
\end{equation}
Scalar modulation preserves the anisotropy and orientation of each
Gaussian. To relate Eq.~\eqref{eq:effective_cov} to the image-space
profile above, let $\mathbf J_k$ denote the Jacobian of the camera
projection at $\mathbf p_k$. Under local linearization, before
pixel filtering, the projected covariance satisfies
\[
    \mathbf J_k\tilde{\Sigma}_k\mathbf J_k^\top
    =s_k^2\,\mathbf J_k\Sigma_k\mathbf J_k^\top .
\]
For a fixed base covariance, the projected width therefore changes
from $r$ to $s_k r$. This explains why increasing $s_k$ can attenuate
fine detail. The bound $0<s_k<2$ applies to the multiplier, while
the original scale $\boldsymbol{\sigma}_k$ remains trainable.

We use a one-sided penalty to regulate expansion relative to $s_k=1$:
\begin{equation}
    \mathcal L_{\mathrm{fs}}
    =
    \frac{1}{|\mathcal V_v|}
    \sum_{k\in\mathcal V_v}
    f_k\,\max(0,s_k-1),
    \label{eq:L_fs}
\end{equation}
where $\mathcal V_v$ denotes the set of Gaussians visible in the current
training view.
For $s_k>1$, stronger frequency evidence increases the penalty for
expansion, discouraging a Gaussian from spreading across fine boundaries.
For $s_k\leq1$, the penalty vanishes, so the regularizer gives no
incentive for further shrinkage.

\paragraph{Frequency-Guided Densification.}
We use the same score $f_k$ to prioritize densification.
Let $g_k$ be the mean norm of the image-plane position gradient over
observations of $G_k$ since the last density update, and let
$\tau_g>0$ be the standard 3DGS threshold. We define
\begin{equation}
    \tau_k
    =
    \frac{\tau_g}{1+\eta f_k},
    \label{eq:freq_densify_threshold}
\end{equation}
where $\eta\geq0$ controls the strength of frequency guidance.
A Gaussian qualifies for densification when
\begin{equation}
    g_k>\tau_k
    \quad\Longleftrightarrow\quad
    g_k(1+\eta f_k)>\tau_g.
    \label{eq:freq_densify}
\end{equation}
Since $f_k\in[0,1]$, the threshold satisfies
$\tau_g/(1+\eta)\leq\tau_k\leq\tau_g$.
At $f_k=0$, we recover the standard criterion. For $\eta>0$,
stronger frequency evidence lowers the gradient required for selection.
Standard 3DGS rules then determine whether to clone or split each
eligible Gaussian.

\paragraph{Interaction between Support and Densification.}
Consider two visible Gaussians with frequency scores $f_h>f_\ell$,
the same multiplier $s>1$, and the same gradient magnitude $g$.
By Eq.~\eqref{eq:L_fs}, the higher-scoring Gaussian contributes
$(f_h-f_\ell)(s-1)/|\mathcal V_v|$ more to the support penalty.
For $\eta>0$, Eq.~\eqref{eq:freq_densify_threshold} also implies
that only the higher-scoring Gaussian qualifies for densification when
\[
    \frac{\tau_g}{1+\eta f_h}<g\leq
    \frac{\tau_g}{1+\eta f_\ell}.
\]
Thus, the same score discourages expansion across a detailed boundary
while making it easier to allocate additional primitives there.

At a fixed optimization state, the adaptive threshold can only match
or fall below $\tau_g$. The final Gaussian count depends on how
cloning, splitting, and pruning interact throughout training.
Variants C and D in Table~\ref{tab:support_modulation_controls}
isolate the effect of Gaussian-specific support weighting by keeping
the densification rule fixed.

\subsection{Stage-wise Optimization with Adaptive Scheduling}
\vspace{-0.3em}
\label{sec:loss}

\paragraph{Adaptive Convergence Trigger.}
Fixed iteration-based schedules may either increase the rendering resolution
prematurely or waste computation after the current stage has saturated.
In Stages~I and~II, ACT monitors two consecutive windows of training losses within the current stage,
$\mathcal W_{\mathrm{prior}}$ and $\mathcal W_{\mathrm{recent}}$.
Their relative improvement is
\begin{equation}
    \delta_t
    =
    \frac{
    \mu(\mathcal W_{\mathrm{prior}})
    -
    \mu(\mathcal W_{\mathrm{recent}})
    }{
    \mu(\mathcal W_{\mathrm{prior}})
    +\epsilon
    },
    \label{eq:converged}
\end{equation}
where $\mu(\cdot)$ denotes the mean loss within a window.
Window averaging reduces fluctuations across training views, and
normalization by the earlier mean accounts for differences in loss scale.
ACT advances the resolution when $0\leq\delta_t<\tau_{\mathrm{act}}$.
The lower bound excludes increases in loss from the saturation criterion.
We use 500 iterations per window and $\tau_{\mathrm{act}}=0.01$.
Stage limits ensure that Stages~II and~III begin no later than
iterations $30{,}001$ and $50{,}001$, respectively.

\paragraph{Progressive Objective Formulation.}
Stages I and II optimize geometric structure at $0.5\times$ and $0.75\times$
of the full rendering resolution, respectively.
Both stages use the standard 3DGS photometric objective
$\mathcal L_{\mathrm{base}}$ together with weighted monocular depth supervision
$\mathcal L_{\mathrm{depth}}$:
\begin{equation}
    \mathcal L_{\mathrm{I,II}}
    =
    \mathcal L_{\mathrm{base}}
    +
    \mathcal L_{\mathrm{depth}}.
    \label{eq:loss_stage12}
\end{equation}

After ACT advances the optimization to Stage III, training proceeds at full
resolution and activates Gaussian-level frequency estimation,
frequency-conditioned support regularization, and frequency-guided
densification.
We also use the DoG map in Eq.~\eqref{eq:dog_mask} to emphasize
reconstruction errors at edges and fine textures:
\begin{equation}
    \mathcal L_{\mathrm{freq}}
    =
    \left\|
    \mathcal M_v
    \odot
    \left(
    \mathbf I_{\mathrm{ren},v}
    -
    \mathbf I_v
    \right)
    \right\|_1,
    \label{eq:freq_loss}
\end{equation}
where $\mathbf I_{\mathrm{ren},v}$ denotes the image rendered from view $v$.
The pixelwise product $\odot$ applies the same weight to all RGB channels,
and $\|\cdot\|_1$ denotes the mean absolute residual over pixels and channels.
We retain the base loss to preserve supervision in smooth regions.
The Stage~III objective is
\begin{equation}
    \mathcal L_{\mathrm{III}}
    =
    \mathcal L_{\mathrm{base}}
    +
    \mathcal L_{\mathrm{depth}}
    +
    \mathcal L_{\mathrm{fs}}
    +
    \lambda_{\mathrm{dog}}
    \mathcal L_{\mathrm{freq}},
    \label{eq:loss_stage3}
\end{equation}
where $\lambda_{\mathrm{dog}}$ controls the contribution of the
frequency-guided reconstruction term. Thus, $\mathcal M_v$ directly weights
pixel residuals, while its accumulated Gaussian-level estimates $f_k$
guide support regularization and densification.

Overall, ACT determines \emph{when} to increase resolution, while $f_k$
guides \emph{where} to allocate additional capacity.

\begin{table*}[t]
\centering
\caption{Comparison of Large-Scale Scene Modeling Methods. The best result for each metric is highlighted in \textbf{bold}. * indicates multi-GPU training. \textbf{GS(M)}: Gaussians (millions); \textbf{Size(G)}: model size (GB); \textbf{Mem(G)}: GPU memory (GB).}
\label{tab:large_scene_modeling_horizontal}
\resizebox{\textwidth}{!}{
\begin{tabular}{l ccc ccc ccc ccc}
\toprule
\multirow{2}{*}{\textbf{Method}} & \multicolumn{3}{c}{\textbf{Building}} & \multicolumn{3}{c}{\textbf{Rubble}} & \multicolumn{3}{c}{\textbf{Residence}} & \multicolumn{3}{c}{\textbf{Sci-Art}} \\
\cmidrule(lr){2-4} \cmidrule(lr){5-7} \cmidrule(lr){8-10} \cmidrule(lr){11-13}
& GS(M) & Size(G) & Mem(G) & GS(M) & Size(G) & Mem(G) & GS(M) & Size(G) & Mem(G) & GS(M) & Size(G) & Mem(G) \\
\midrule
CityGaussian* & 9.65 & 3.18 & $>$24 & 9.91 & 2.29 & $>$24 & 9.66 & 2.23 & $>$24 & 3.79 & 0.89 & $>$24 \\
3DGS          & 12.94 & 2.99 & $>$24 & 8.58 & 2.08 & $>$24 & 8.68 & 2.01 & $>$24 & 3.55 & 0.84 & $>$24 \\
CityGS-X*     & 9.97 & 3.02 & 14.35 & 10.21 & 2.93 & 14.12 & 11.23 & 3.28 & 15.23 & 4.56 & 1.23 & 12.46 \\
\textbf{Ours} & \textbf{6.39} & \textbf{1.28} & \textbf{12.09} & \textbf{5.89} & \textbf{1.27} & \textbf{11.45} & \textbf{5.26} & \textbf{1.29} & \textbf{9.31} & \textbf{1.98} & \textbf{0.45} & \textbf{10.82} \\
\bottomrule
\end{tabular}
}
\end{table*}

\begin{figure}[t]
  \centering
  \includegraphics[width=0.95\columnwidth]{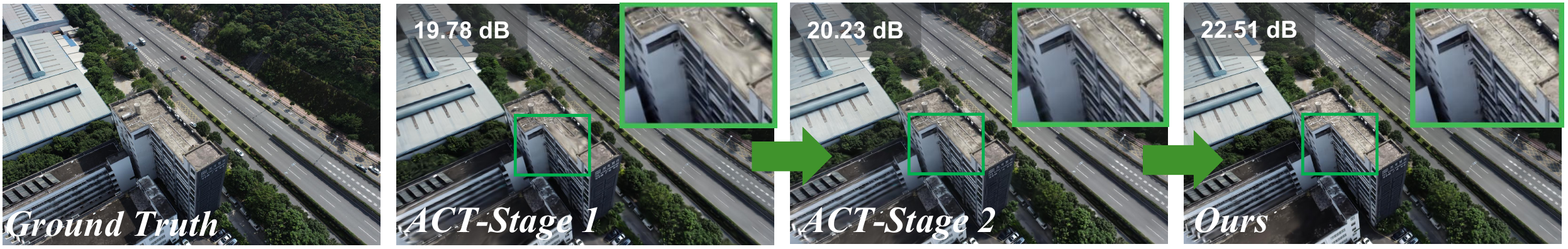}
  \caption{
  Rendering results across the three ACT-controlled optimization stages.
  }
  \label{fig:act-iter}
\end{figure}

\section{Experiments}

\begin{table}[t]
\centering
\small

\caption{{
Comparison with recent large-scale Gaussian Splatting methods
on A5000 GPUs.
The upper block reports averages over Building, Rubble, Residence,
and Sci-Art using a single GPU.
The lower block compares SSAGS and SpecGS within the same CityGS
pipeline on Rubble using $6\times$A5000 GPUs.
Peak GPU memory is reported in GB; -- denotes an unavailable value.
}}
\label{tab:recent_efficiency}

\setlength{\tabcolsep}{3pt}
\resizebox{0.85\columnwidth}{!}{%
\begin{tabular}{lccccc}
\toprule
Method
& Hardware
& Setting
& PSNR$\uparrow$
& Training Time$\downarrow$
& Peak GPU Mem.$\downarrow$ \\
\midrule
MixGS
& $1\times$ A5000
& Avg.\ 4 scenes
& 24.12
& 14 h 32 min
& 13.50 \\

\textbf{SpecGS}
& $1\times$ A5000
& Avg.\ 4 scenes
& \textbf{23.46}
& \textbf{45 min}
& \textbf{10.92} \\
\midrule
SSAGS+CityGS
& $6\times$ A5000
& Rubble
& 27.33
& 84 min
& 19.21 \\

\textbf{SpecGS+CityGS}
& $6\times$ A5000
& Rubble
& \textbf{27.43}
& \textbf{21 min}
& \textbf{6.36} \\
\bottomrule
\end{tabular}%
}
\end{table}

\subsection{Experimental Setup}
\vspace{-0.3em}

Our experiments cover four representative scenes drawn from two datasets:
Building and Rubble from Mill-19~\citep{mill}, and Residence and Sci-Art
from UrbanScene3D~\citep{urbanscene}.
Unless otherwise specified, all experiments are conducted on a single
NVIDIA A5000 GPU.
Additional comparisons on other datasets and further implementation details
are provided in Sec.~\ref{sec:additional_experiments} and
Sec.~\ref{Implementation Details}.

Following the original 3DGS preprocessing protocol, images wider than
1600 pixels are automatically resized to a width of 1600 pixels when the
resolution parameter is set to $-1$; we refer to this setting as
\emph{Full Resolution}.
ACT starts from further downsampled versions of this resolution and
progressively increases the rendering scale, providing a consistent
coarse-to-fine optimization schedule.
We further evaluate SpecGS on additional large- and small-scale scenes in
the supplementary material.

\subsection{Toy Experiments}
\label{subsec:toy}

We conduct a controlled 1D signal-fitting study using several
mixture-based representations, including Gaussian Mixture Models (GMM),
Difference of Gaussians (DoG), Generalized Exponential Family (GEF),
Laplacian of Gaussian (LoG), and the SpecGS-inspired formulation.
The target signals span smooth low-frequency profiles and increasingly
high-frequency structures, allowing us to examine how localized basis
adaptation affects fitting efficiency under a limited component budget.
Performance is measured by the fitting error between the reconstructed
and ground-truth signals.
As shown in Fig.~\ref{fig:diff-signal},
adaptive localized representations are particularly beneficial for signals
containing sharp transitions and high-frequency variations.
This controlled study serves as empirical motivation for allocating
representation capacity according to local frequency demand, rather than
as a reduced implementation of the full 3D SpecGS pipeline.
Additional results are provided in Supplementary
Sec.~\ref{sec:1d_simulation}.

\subsection{Main Experiments}
\vspace{-0.3em}

\noindent
\textbf{Novel View Synthesis.}
As shown in Tab.~\ref{tab:vsrenders} and Fig.~\ref{fig:rendervs},
SpecGS achieves competitive or superior rendering quality across the four
benchmark scenes compared with representative 3DGS-based city-scale methods.
In particular, SpecGS achieves the best PSNR on Building and Rubble and
competitive perceptual quality across the remaining scenes.
Qualitative comparisons further show that SpecGS preserves fine structural
details, including building edges, window frames, and surface textures,
while avoiding excessive smoothing.
The progressive improvements shown in Fig.~\ref{fig:act-iter} also
illustrate how coarse geometry is first established before full-resolution
fine-detail refinement.

\begin{figure}[t]
  \centering
  \includegraphics[width=0.95\columnwidth]{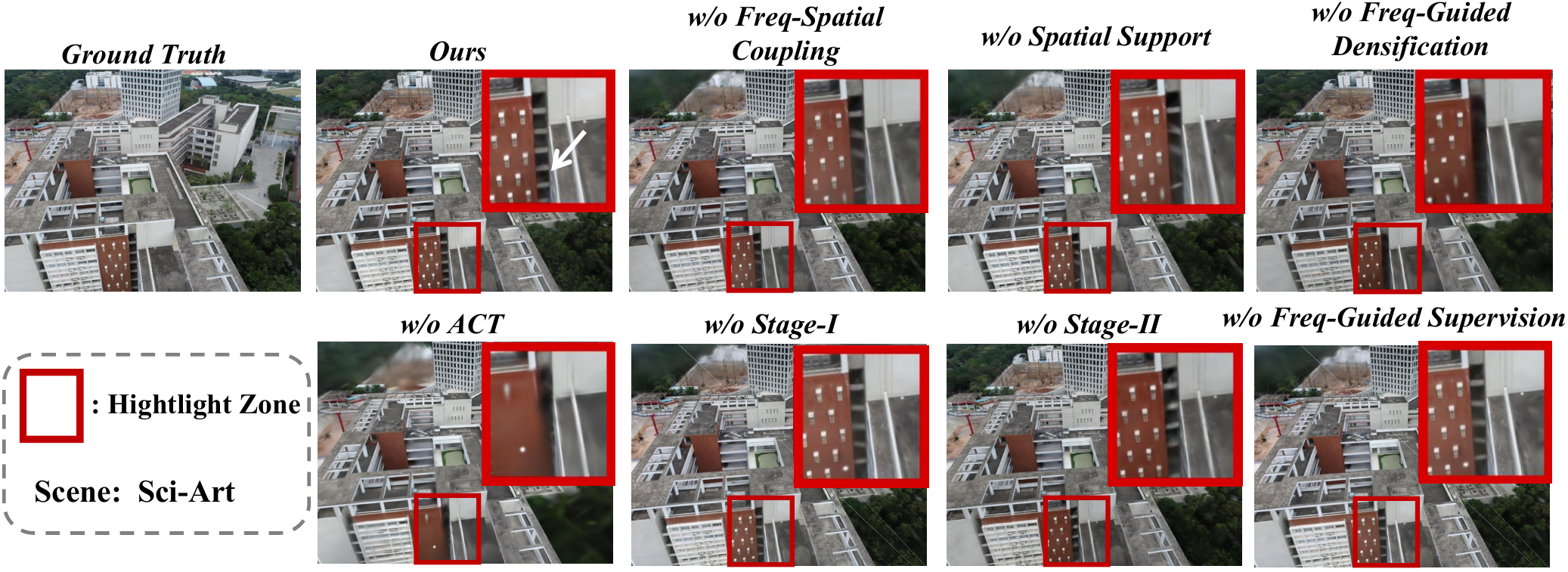}
  \caption{
  Visual comparison of ablation variants on Sci-Art~\citep{urbanscene}.
  The full model better preserves both structural integrity and fine-scale
  texture.
  }
  \label{fig:ablation_vis}
\end{figure}

\begin{wraptable}{l}{0.55\textwidth}
    \centering
    \vspace{-1.5em}
    \small

    \caption{{
    Core design module ablation study averaged over Building,
    Rubble, Residence, and Sci-Art.
    Each variant removes one core design module of SpecGS.
    Memory is reported in GB and training time in minutes.
    }}
    \label{tab:ablation_core_modules}
    \vspace{-1.5em}
    \setlength{\tabcolsep}{4pt}
    \resizebox{\linewidth}{!}{%

    \begin{tabular}{lccc}
        \toprule
        Variant
        & PSNR$\uparrow$
        & Mem(G)$\downarrow$
        & Time(min)$\downarrow$ \\
        \midrule
        w/o Spatial Support
        & 22.87 & $>24$ & 125 \\

        w/o Freq-Guided Densification
        & 23.08 & 22.31 & 108 \\

        w/o Freq-Spatial Coupling
        & 23.17 & 14.48 & 68 \\

        w/o Freq-Guided Supervision
        & 23.42 & 11.12 & 47 \\

        \midrule
        \textbf{Ours}
        & \textbf{23.46}
        & \textbf{10.92}
        & \textbf{45} \\
        \bottomrule
    \end{tabular}%
    }
    \vspace{-1.5em}
\end{wraptable}

\vspace{-0.3em}
\noindent
\textbf{Memory and Computational Efficiency.}
As reported in Tab.~\ref{tab:large_scene_modeling_horizontal},
SpecGS performs large-scale reconstruction on a single GPU, whereas several
city-scale baselines either require multi-GPU training or exceed 24\,GB of
GPU memory.
Across the evaluated scenes, SpecGS uses substantially fewer Gaussian
primitives and smaller model sizes without introducing explicit pruning or
post-training distillation.
These results support the effectiveness of frequency-guided support
regulation and densification prioritization in reducing unnecessary primitive
allocation while maintaining reconstruction quality.
A more detailed analysis is provided in Sec.~\ref{sec:analysis}.

\begin{wraptable}{r}{0.55\textwidth}
    \centering
    \vspace{-1.5em}
    \small
    \caption{
    Sensitivity to the transition point of the Stage-III DoG bandwidth schedule.
    }
    \label{tab:dog_transition}
    \setlength{\tabcolsep}{3.5pt}
    \begin{tabular}{ccccc}
        \toprule
        \multirow{2}{*}{$t_{\mathrm{prog}}$ (\%)} &
        \multicolumn{2}{c}{Sci-Art} &
        \multicolumn{2}{c}{Building} \\
        \cmidrule(lr){2-3}\cmidrule(lr){4-5}
        & PSNR$\uparrow$ & GS(M)$\downarrow$
        & PSNR$\uparrow$ & GS(M)$\downarrow$ \\
        \midrule
        45 & 22.61 & 1.98 & 22.83 & 6.39 \\
        50 & \textbf{22.62} & 1.98 & 22.84 & 6.39 \\
        55 & 22.59 & 1.98 & \textbf{22.86} & 6.39 \\
        \bottomrule
    \end{tabular}
    \vspace{-1.5em}
\end{wraptable}

\noindent
{
\textbf{Single- and Multi-GPU Efficiency.}
Tab.~\ref{tab:recent_efficiency} compares reconstruction quality,
training time, and peak GPU memory on the same A5000 hardware.
Across the four scenes, SpecGS requires substantially less
training time and lower peak GPU memory than MixGS~\citep{mixgs}.
SpecGS also integrates into the CityGS~\citep{citygsv1}
framework for parallel training.
On Rubble, under the same $6\times$A5000 configuration,
SpecGS+CityGS achieves slightly higher PSNR than
SSAGS+CityGS~\citep{SSAGS}, with $4\times$ faster training
and lower peak GPU memory.
These results support the efficiency of SpecGS in both
single-GPU and multi-GPU reconstruction.
}

\begin{wraptable}{r}{0.55\textwidth}
    \centering
    \vspace{-1.5em}
    \small

    \caption{{
    Training strategy ablation study on the Sci-Art
    dataset~\citep{urbanscene}.
    Each variant removes one training component of SpecGS.
    Time is reported in minutes.
    }}
    \label{tab:ablation_training_strategies}

    \setlength{\tabcolsep}{4pt}
    \resizebox{0.85\linewidth}{!}{%
    \begin{tabular}{lcccc}
        \toprule
        Variant
        & PSNR$\uparrow$
        & SSIM$\uparrow$
        & LPIPS$\downarrow$
        & Time$\downarrow$ \\
        \midrule
        w/o Stage-I
        & 21.80 & 0.791 & 0.240 & 59 \\

        w/o Stage-II
        & 22.00 & 0.804 & 0.225 & 51 \\

        w/o ACT
        & 20.20 & 0.782 & 0.220 & \textbf{45} \\

        \midrule
        \textbf{Ours}
        & \textbf{22.62}
        & \textbf{0.815}
        & \textbf{0.208}
        & 46 \\
        \bottomrule
    \end{tabular}%
    }
    \vspace{-1.5em}
\end{wraptable}

\subsection{Ablation Studies}
\label{subsec:ablation}

We conduct ablation studies on the Mill-19~\citep{mill}
and UrbanScene3D~\citep{urbanscene}
{
using a single NVIDIA A5000 GPU by default.
Experiments requiring more than 24 GB of GPU memory are
completed on NVIDIA A800 GPUs.
}
Visual comparisons are provided in Fig.~\ref{fig:ablation_vis}.
We evaluate two aspects of SpecGS: the frequency-guided adaptation modules
(Tab.~\ref{tab:ablation_core_modules}) and the progressive optimization
strategy (Tab.~\ref{tab:ablation_training_strategies}).

\vspace{-0.3em}
\noindent
\textbf{Core Design Modules.}
We ablate four components.
(i) \emph{w/o Spatial Support}
{
fixes the support multiplier at $s_k=1$ while retaining optimization
of the original Gaussian scales.
This increases memory usage beyond 24 GB, highlighting the
resource-efficiency benefit of the full support module.
}
(ii) \emph{w/o Freq-Guided Densification} removes the frequency-conditioned
densification priority and restores the standard densification criterion,
leading to substantially higher memory consumption and lower reconstruction
quality.
(iii) \emph{w/o Freq-Spatial Coupling}
{
retains the learnable support multiplier and the support regularizer
$\mathcal{L}_{\mathrm{fs}}$, but replaces Gaussian-specific frequency
weights with the mean frequency score of the currently visible Gaussians.
This removes spatially varying frequency conditioning and degrades
both reconstruction quality and memory efficiency.
}
(iv) \emph{w/o Freq-Guided Supervision} removes the DoG-weighted
high-frequency reconstruction term, reducing the recovery of fine-scale
details.
Together, these results show that Gaussian-level frequency evidence is useful
both for regulating spatial support and for directing additional capacity
toward detail-rich regions.

\noindent
\textbf{DoG Schedule Sensitivity.}
We further examine the transition point of the triangular DoG bandwidth
schedule within Stage~III.
As shown in Tab.~\ref{tab:dog_transition}, varying
$t_{\mathrm{prog}}$ from 45\% to 55\% results in only minor PSNR changes
while leaving the Gaussian count unchanged on both scenes.
This indicates that SpecGS is insensitive to the exact transition point,
and we therefore use 50\% as a fixed default across all experiments.

\vspace{-0.3em}
\noindent
\textbf{Training Strategies.}
As shown in Tab.~\ref{tab:ablation_training_strategies}, removing either
Stage I or Stage II degrades reconstruction quality, indicating that
coarse- and intermediate-resolution optimization provides an important
geometric foundation before full-resolution refinement.
Removing ACT leads to the largest performance degradation, further
demonstrating the importance of adapting resolution progression to
optimization saturation.
{Training takes 45 minutes without ACT and
46 minutes with the full strategy.
Thus, ACT improves reconstruction quality at
a comparable training cost in this experiment.
}

\section{Conclusion}
\vspace{-0.3em}
To address the scalability challenges of city-scale 3D Gaussian Splatting,
we propose SpecGS, a frequency-guided framework that allocates Gaussian
representation capacity according to local high-frequency demand.
SpecGS aggregates image-space frequency evidence into Gaussian-level scores,
which condition spatial-support regularization and densification priority,
thereby reducing unnecessary primitive allocation while preserving fine-scale
details. Together with the ACT-controlled coarse-to-fine optimization strategy,
SpecGS enables memory-efficient large-scale reconstruction on a single GPU.
Experiments across multiple benchmarks demonstrate a favorable
quality--efficiency trade-off with substantially fewer primitives and reduced
memory consumption.

\section*{Acknowledgements}
This research work was supported by the National Science and Technology Major Project under Grant No.~2026ZD0128400. B.Z. was supported by the Zhejiang Provincial Natural Science Foundation of China under Grant No.~LD24F020007.

\section*{AI Use Statement}
Generative AI tools were used only for language polishing, grammar correction, and improving the clarity of the manuscript. They were not used to generate experimental results, perform data analysis, or make scientific claims. All technical content, experiments, and conclusions were produced and verified by the authors.

\section*{Ethics Statement}
This work focuses on efficient 3D scene reconstruction and does not involve human subjects, personal data, or sensitive attributes. All experiments are conducted on publicly available research datasets following their intended academic use. We are not aware of any direct ethical concerns specific to the proposed method.

\section*{Reproducibility Statement}
We provide detailed descriptions of the model architecture, optimization objectives, training schedule, hyperparameters, datasets, and evaluation protocols in the main paper and supplementary material. All experiments use consistent settings unless otherwise specified. We plan to release the implementation and configuration files to facilitate reproduction of the reported results.

\bibliography{iclr2027_conference}
\bibliographystyle{iclr2027_conference}

\newpage
\appendix

\newpage
\appendix
\onecolumn
\section{Implementation Details of SpecGS}
\label{Implementation Details}

{
Unless otherwise specified, experiments use a single NVIDIA A5000.
Runs exceeding 24 GB of GPU memory are completed on NVIDIA A800
GPUs, and their reconstruction metrics are obtained from the
completed runs.
Memory refers to peak GPU memory during training; for distributed
methods, we report the maximum per-device peak rather than
the aggregate across GPUs.
}

All experiments are conducted using a unified training protocol across
datasets and scenes. Training follows a three-stage coarse-to-fine
curriculum with a total budget of $100{,}000$ iterations.
Following the standard 3DGS preprocessing protocol, the downsampled
training images are treated as the effective full resolution.
Stages~I and II operate at $0.5\times$ and $0.75\times$ of this
resolution, respectively, while Stage~III performs full-resolution
frequency-guided refinement.

Stage transitions are primarily governed by the Adaptive Convergence
Trigger (ACT), which monitors optimization saturation using consecutive
loss windows and advances the rendering resolution once the relative
improvement falls below the predefined threshold.
{
ACT compares two consecutive loss windows of 500 iterations each,
using a relative-improvement threshold of $10^{-2}$.
Stage limits provide fallback transitions to Stages II and III
at iterations 30,001 and 50,001, respectively, with training
ending at iteration 100,000.
}

The total iteration budget is mainly used to support stable optimization
across multiple resolution stages rather than to obtain gains from
prolonged training. As shown in
Tab.~\ref{tab:iter_analysis}, increasing vanilla 3DGS training from
30k to 100k iterations improves PSNR by only $0.03$\,dB, while extending
SpecGS from 100k to 200k iterations changes PSNR by only $0.01$\,dB.
This indicates that the adopted training budget primarily supports the
progressive optimization procedure.

For the bounded spatial-support parameterization in
Eq.~\ref{eq:support_scale}, we use $\gamma=0.1$.
During Stage~III, the Gaussian-level frequency score $f_k$ is maintained
according to the EMA formulation in the main paper and is used to
condition spatial-support regularization and densification priority.
{
The frequency EMA assigns weight $0.1$ to new observations,
and the densification guidance strength is $\eta=1.0$.
}
The DoG kernels maintain the bandwidth relation
$\kappa_2=2\kappa_1$, and the frequency-guided reconstruction term is
weighted by $\lambda_{\mathrm{dog}}=0.5$.
The DoG bandwidth follows the Stage-III triangular schedule described
in Sec.~\ref{sec:Frequency-Guided}, with its transition fixed at
$t_{\mathrm{prog}}=50\%$.
{
The scheduled DoG base bandwidth ranges from $0.1$ to $5.1$ pixels.
}

{
Densification and associated pruning are performed every
100 iterations within each stage's densification window.
Depth supervision uses Depth Anything V2 predictions with
scale-and-offset alignment and a masked inverse-depth $L_1$ loss.
The depth-loss weight decays exponentially from $1.0$ to $0.01$
over training.
}
All remaining densification, pruning, and photometric optimization
settings follow the standard 3DGS pipeline unless otherwise specified.

\section{Additional Experiments and Analysis}
\label{sec:additional_experiments}

\subsection{More Experimental Validation on Generalization and Scalability}

\paragraph{Evaluation on large-scale urban scenes.}
To further evaluate the scalability of SpecGS beyond the main benchmarks,
we conduct experiments on the city-scale GauU-Scene dataset~\citep{GauU-scene}.
As shown in Table~\ref{tab:comparison}, SpecGS achieves the highest PSNR
on both the ``Russian'' and ``Village'' scenes while remaining feasible on
a single GPU.
On ``Village'', SpecGS achieves 25.76\,dB PSNR using only 3.21M Gaussians,
with a model size of 0.76\,GB, 14.93\,GB peak GPU memory, and 67 minutes of
training.
Compared with the strongest baseline in PSNR, this corresponds to a
0.13\,dB improvement while substantially reducing the Gaussian count.
On ``Russian'', SpecGS similarly achieves the highest PSNR and the shortest
training time among the compared methods.
These results demonstrate that the proposed frequency-guided allocation
strategy remains effective when applied to additional large-scale scenes.

\begin{figure*}[t]
\centering
\includegraphics[width=\linewidth]{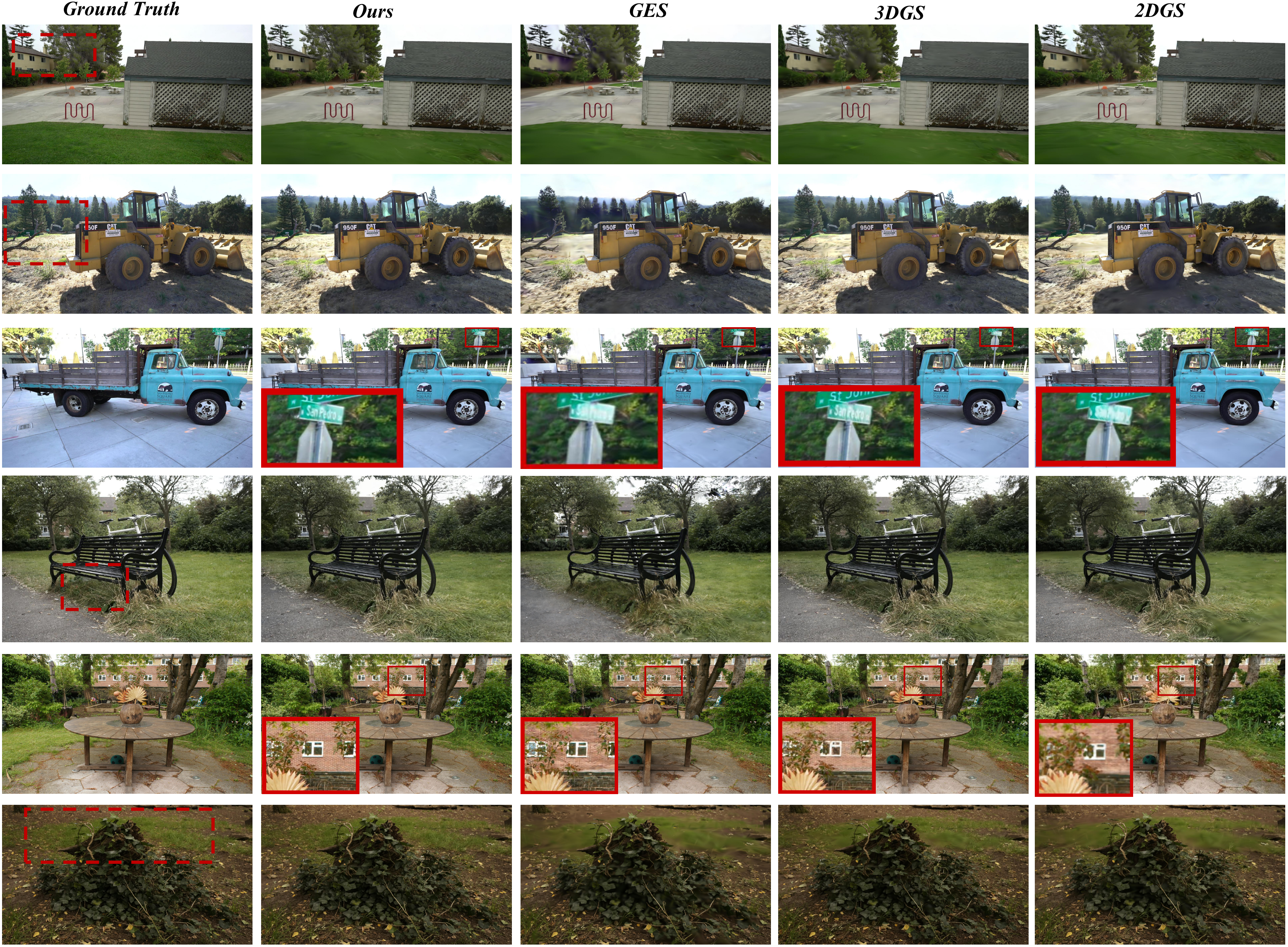}
\caption{\textbf{Comparative Visualization Across Methods.} Displayed are side-by-side comparisons between our proposed method and established techniques alongside their respective ground truth imagery. Specifically, we present comparative analyses of various methods on two benchmark datasets, namely Mip-NeRF360~\cite{mip} and Tanks \& Temples~\citep{TNT}.}
\label{fig:sup-tnt-360}
\end{figure*}

\paragraph{Evaluation on standard benchmarks.}
We further evaluate SpecGS on the widely used Mip-NeRF360~\citep{mip}
and Tanks \& Temples~\citep{TNT} benchmarks.
As reported in Table~\ref{tab:quantitative_comparison}, SpecGS achieves
the highest PSNR and SSIM on both datasets while using the fewest Gaussian
primitives and the lowest GPU memory among the evaluated methods.
Its LPIPS remains competitive with the strongest perceptual baselines.
These results indicate that the benefit of frequency-guided support
regulation and primitive allocation is not restricted to large-scale
urban scenes.
Qualitative comparisons in Fig.~\ref{fig:sup-tnt-360} further show that
SpecGS preserves fine structures and object boundaries across these
general-scene benchmarks.

\paragraph{Comparison with Mip-Splatting.}
We additionally compare SpecGS with Mip-Splatting, which primarily
addresses aliasing by integrating Gaussian responses over pixel
footprints.
While this strategy improves multi-scale rendering, it does not explicitly
adapt primitive allocation according to local high-frequency demand.

As shown in Table~\ref{tab:mip_comparison}, Mip-Splatting produces
substantially more Gaussians and requires considerably higher GPU memory
across all four scenes.
In contrast, SpecGS uses Gaussian-level frequency evidence to regulate
spatial support and prioritize densification in detail-rich regions,
thereby reducing unnecessary primitive allocation while achieving higher
reconstruction quality in these experiments.

\paragraph{Comparison with FDS-GS.}
We also compare SpecGS with FDS-GS on the Rubble scene.
As shown in Table~\ref{tab:fdsgs}, SpecGS improves PSNR from
25.12 to 25.85 and SSIM from 0.729 to 0.801, while reducing LPIPS
from 0.301 to 0.210.
In the corresponding reproduced experiments, FDS-GS requires more than
30\,GB of peak GPU memory, whereas SpecGS uses 11.45\,GB.
This comparison provides additional evidence that frequency-guided
capacity allocation can improve reconstruction quality without relying
on excessive memory consumption.

\begin{figure*}[t]
\centering
\includegraphics[width=\linewidth]{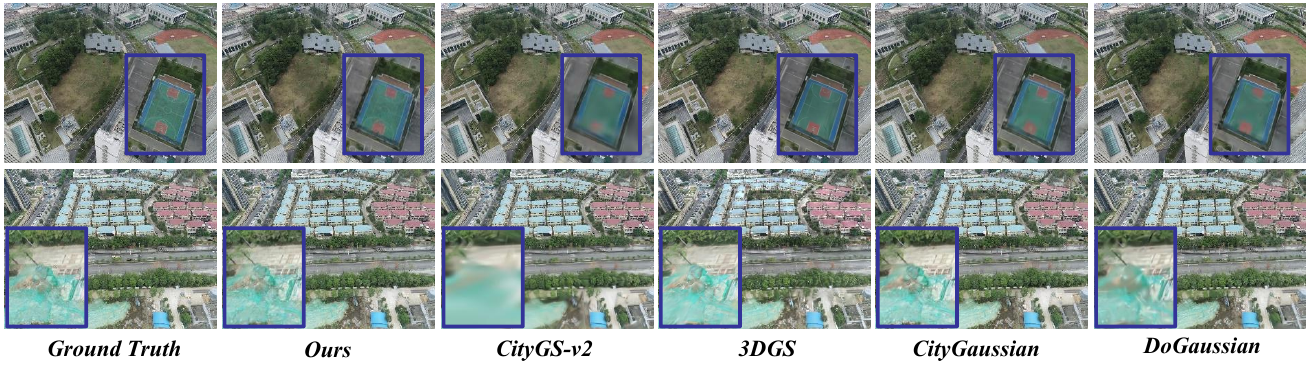}
\caption{Qualitative results of ours and other methods in image rendering on GauU-Scene~\citep{GauU-scene}.}
\label{fig:render-gau}
\end{figure*}

\begin{figure*}[t]
\centering
\includegraphics[width=\linewidth]{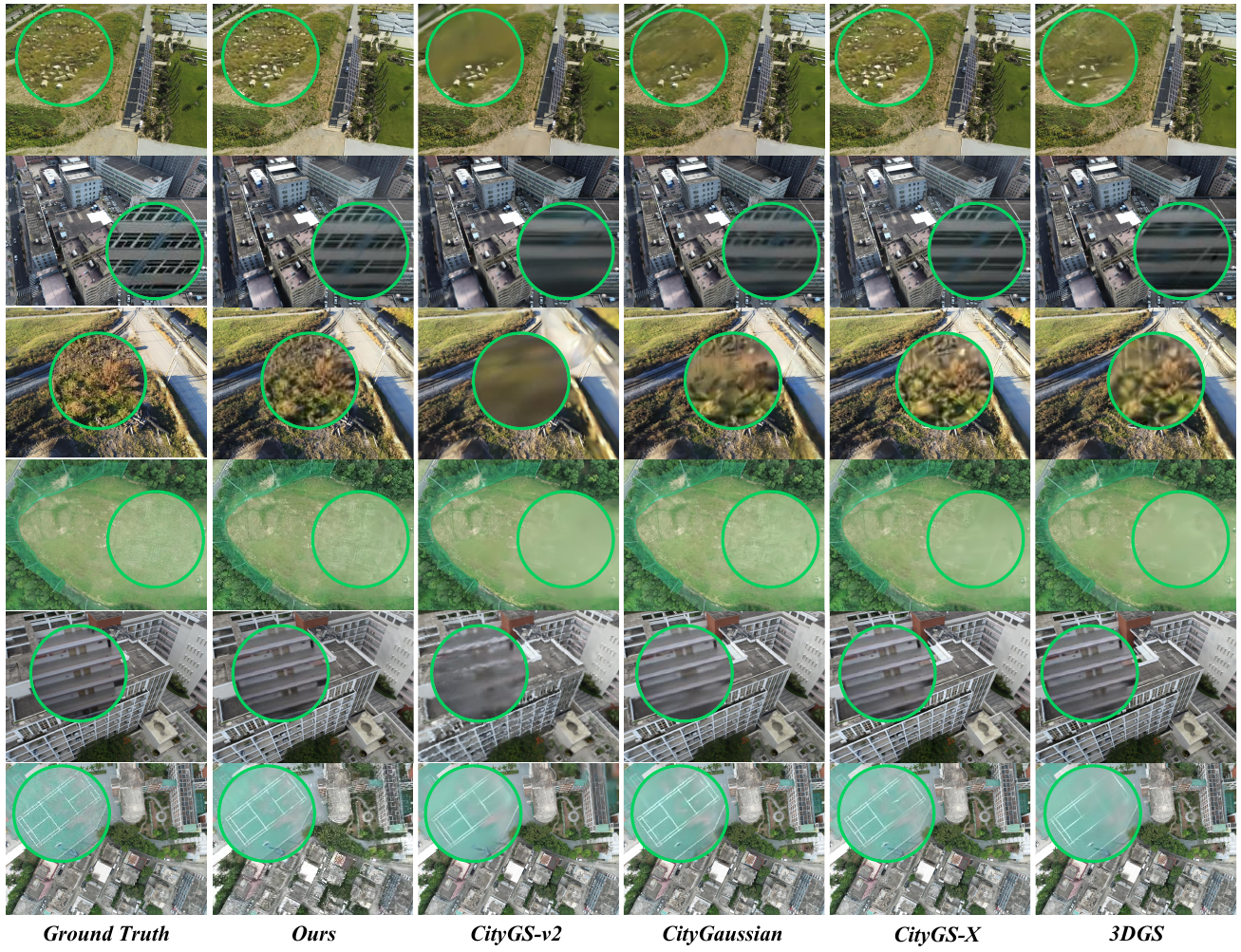}
\caption{Qualitative results of ours and other methods in image rendering on GauU-Scene dataset~\citep{GauU-scene}, mill19 dataset~\citep{mill} and the UrbanScene3D dataset~\citep{urbanscene}.}
\label{fig:sup-gau-mill-urban}
\end{figure*}

\paragraph{Qualitative results.}
Visual comparisons in Fig.~\ref{fig:render-gau} show that SpecGS
reconstructs fine-scale structures such as architectural edges, window
frames, and surface textures while avoiding excessive smoothing.
Additional cross-method and cross-scene comparisons are provided in
Fig.~\ref{fig:sup-gau-mill-urban}.
Together with the quantitative results above, these comparisons demonstrate
that SpecGS maintains a favorable quality--efficiency trade-off across
different scene scales and datasets.

\begin{table}[t]
\centering
\caption{Impact of training iterations on performance in Sci-Art scene~\citep{urbanscene}.}
\label{tab:iter_analysis}
\begin{tabular}{l c c c c}
\toprule
Method & Iters & SSIM $\uparrow$ & PSNR $\uparrow$ & LPIPS $\downarrow$ \\
\midrule
3DGS & 30k  & 0.791 & 24.13 & 0.262 \\
3DGS & 100k & 0.793 & 24.16 & 0.258 \\
\midrule
Ours & 100k & 0.815 & 22.62 & 0.208 \\
Ours & 200k & 0.815 & 22.63 & 0.207 \\
\bottomrule
\end{tabular}
\end{table}

\begin{table}[t]
\centering
\caption{Comparison with Mip-Splatting across different scenes.}
\label{tab:mip_comparison}
\resizebox{\linewidth}{!}{
\begin{tabular}{l l c c c c c c}
\toprule
Scene & Method & GS (M) $\downarrow$ & Size (GB) $\downarrow$ & Mem (GB) $\downarrow$ & PSNR $\uparrow$ & SSIM $\uparrow$ & LPIPS $\downarrow$ \\
\midrule
\multirow{2}{*}{Building} 
& Mip-Splatting & 19.67 & 4.62 & $>$60 & 20.65 & 0.684 & 0.345 \\
& Ours          & \textbf{6.39} & \textbf{1.28} & \textbf{12.09} & \textbf{22.84} & \textbf{0.804} & \textbf{0.210} \\
\midrule
\multirow{2}{*}{Rubble} 
& Mip-Splatting & 17.21 & 4.04 & $>$60 & 24.04 & 0.724 & 0.323 \\
& Ours          & \textbf{5.89} & \textbf{1.27} & \textbf{11.45} & \textbf{25.85} & \textbf{0.801} & \textbf{0.210} \\
\midrule
\multirow{2}{*}{Residence} 
& Mip-Splatting & 20.03 & 4.70 & $>$60 & 20.98 & 0.747 & 0.272 \\
& Ours          & \textbf{5.26} & \textbf{1.29} & \textbf{9.31}  & \textbf{22.51} & \textbf{0.825} & \textbf{0.205} \\
\midrule
\multirow{2}{*}{Sci-Art} 
& Mip-Splatting & 6.11 & 1.43 & $>$40 & 21.74 & 0.806 & 0.257 \\
& Ours          & \textbf{1.98} & \textbf{0.45} & \textbf{10.82} & \textbf{22.62} & \textbf{0.815} & \textbf{0.208} \\
\bottomrule
\end{tabular}
}
\end{table}

\subsection{Extension to Multi-GPU Training}
\label{sec:multi_gpu_extension}

SpecGS is designed primarily as a standalone single-GPU framework.
We nevertheless investigate whether its frequency-guided allocation
mechanism remains compatible with existing distributed reconstruction
pipelines.
For this purpose, we integrate SpecGS into the CityGS~\citep{citygsv1}
multi-GPU framework and compare it with SSAGS, which is also built upon
CityGS.

Table~\ref{tab:ssags_full} reports a controlled comparison across the
four urban scenes using two densification thresholds,
denoted by ``L'' ($0.00012$) and ``S'' ($0.00015$).
The results show complementary behavior across scenes.
SpecGS+CityGS performs particularly well on Building and Rubble,
achieving higher PSNR under both threshold settings and generally
competitive SSIM and LPIPS.
On Residence, the two methods exhibit closely matched performance,
whereas SSAGS+CityGS performs better on Sci-Art.
These results indicate that SpecGS remains competitive when incorporated
into the same system-level partitioning framework, rather than relying on
an advantage from a different distributed training pipeline.

We further perform a controlled training-efficiency comparison on Rubble
using the same CityGS pipeline and $6\times$ NVIDIA A5000 GPUs.
As shown in Table~\ref{tab:ssags_efficiency},
SpecGS+CityGS achieves 27.43\,dB PSNR, 0.841 SSIM, and 0.185 LPIPS,
compared with 27.33\,dB, 0.839, and 0.191 for SSAGS+CityGS.
More importantly, the training time is reduced from 84 minutes to
21 minutes under the same hardware configuration.
Thus, although SpecGS is designed for single-GPU reconstruction,
its frequency-guided allocation mechanism can also be integrated into
multi-GPU reconstruction pipelines without sacrificing its computational
efficiency.

\subsection{Efficiency of Frequency-Guided Supervision}
\label{sec:dog_efficiency}

We analyze the additional computational cost introduced by the
DoG-based frequency-guided supervision used during Stage~III.
Following the standard 3DGS preprocessing protocol, the downsampled
training images are treated as the effective full-resolution inputs.
The DoG response is therefore computed at the resolution actually used
for Stage-III optimization rather than at the original raw dataset
resolution.

The DoG computation requires only two Gaussian filtering operations
followed by a point-wise difference and normalization.
As shown in Fig.~\ref{fig:representation_efficiency_overhead}(b),
the additional GPU memory remains below 80\,MB throughout Stage~III,
which is small relative to the overall memory footprint of the
reconstruction model.

We further quantify its practical effect in
Table~\ref{tab:dog_fps}.
Removing frequency-guided supervision reduces PSNR from 22.62 to
22.15, while the measured GPU memory changes only from 10.82\,GB
to 10.92\,GB.
The measured rendering throughput also remains comparable
(111.17 versus 107.23 FPS).
These results indicate that the DoG-based supervision provides a clear
reconstruction benefit while introducing negligible memory and runtime
overhead in the evaluated setting.

\subsection{Frequency-Domain Analysis of Reconstruction Fidelity}
\label{sec:frequency_analysis}

We further analyze the reconstructed images in the frequency domain to
examine whether the proposed frequency-guided allocation strategy improves
the recovery of fine-scale scene content.
Importantly, this analysis concerns the spectral characteristics of the
reconstructed outputs rather than the intrinsic expressiveness of individual
Gaussian primitives.
SpecGS does not introduce an explicit spectral carrier or learnable
frequency parameter into the 3D Gaussian representation.

All analyses in this subsection are conducted on the Rubble
scene~\citep{mill}.
For each rendered image, we remove the DC component and compute its
two-dimensional Fourier spectrum.
We then radially aggregate the spectral responses to compare how different
methods distribute reconstruction energy across spatial-frequency ranges.

As shown in Fig.~\ref{fig:supfourier}(a), SpecGS preserves more
high-frequency content than 3DGS and CityGS.
This observation is consistent with the qualitative results, where SpecGS
better retains fine structures, boundaries, and local texture details.

Higher high-frequency energy alone, however, does not necessarily imply
more accurate reconstruction, since spurious artifacts may also increase
spectral energy.
We therefore additionally analyze the frequency distribution of the
reconstruction error between the rendered image and the ground truth.
As shown in Fig.~\ref{fig:supfourier}(b), SpecGS exhibits lower
reconstruction error across the analyzed frequency ranges, with the most
noticeable improvement in the high-frequency regime.
Together with Fig.~\ref{fig:supfourier}(a), this indicates that the
additional high-frequency content preserved by SpecGS corresponds to
more accurate detail reconstruction rather than simple spectral
amplification.

We further examine the spatial-support distribution of the optimized
Gaussians.
As shown in Fig.~\ref{fig:supfourier}(c), SpecGS allocates a larger
fraction of its representation to compact-support Gaussians than standard
3DGS.
This trend is consistent with the proposed frequency-guided adaptation
mechanism: stronger high-frequency evidence imposes greater resistance
to excessive support expansion while simultaneously increasing
densification priority in detail-rich regions.

Overall, the frequency-domain analysis provides complementary evidence
that SpecGS recovers fine-scale scene content more accurately while
maintaining a compact representation.
We emphasize that these observations should not be interpreted as evidence
that individual SpecGS Gaussians possess an explicit frequency modulation
or intrinsically larger spectral bandwidth.
Instead, the improvement arises from frequency-guided spatial-support
regulation and more selective Gaussian capacity allocation.

\subsection{{
Controlled Comparisons with Matched Gaussian Budgets}}
\label{subsec:controlled_gaussian_budgets}

{
We compare SpecGS with FDS-GS and Taming-3DGS using the same
input images, depth information, hardware, and target Gaussian budgets.
Both baselines receive depth supervision.
For FDS-GS, we introduce the Gaussian-count scheduling mechanism
of Taming-3DGS while retaining its scale parameterization,
densification eligibility criteria, and pruning mechanism.
We denote this budget-controlled variant as FDS-GS$^{*}$.
We additionally equip both baselines with ACT to evaluate whether
the advantages of SpecGS persist when the baselines also receive
adaptive resolution scheduling.
}

\begin{table*}[t]
\centering
\small
\caption{{
Controlled comparisons on Mill-19 and UrbanScene3D with
matched target Gaussian budgets.
All methods use the same input images, depth information,
and hardware.
FDS-GS$^{*}$ incorporates Gaussian-count scheduling from
Taming-3DGS; +ACT additionally applies adaptive resolution scheduling.
$N_{\mathrm{GS}}$ is reported in millions and memory in GB.
Best quality and memory results within each dataset are bold.
}}
\label{tab:controlled_gaussian_budgets}
\setlength{\tabcolsep}{4pt}
\resizebox{\textwidth}{!}{%
\begin{tabular}{lccccc ccccc}
\toprule
\multirow{2}{*}{Method}
& \multicolumn{5}{c}{Mill-19}
& \multicolumn{5}{c}{UrbanScene3D} \\
\cmidrule(lr){2-6}
\cmidrule(lr){7-11}
& SSIM$\uparrow$
& PSNR$\uparrow$
& LPIPS$\downarrow$
& $N_{\mathrm{GS}}$
& Mem.$\downarrow$
& SSIM$\uparrow$
& PSNR$\uparrow$
& LPIPS$\downarrow$
& $N_{\mathrm{GS}}$
& Mem.$\downarrow$ \\
\midrule
FDS-GS$^{*}$
& 0.745 & 23.23 & 0.389 & 6.14 & \textbf{10.9}
& 0.737 & 22.46 & 0.273 & 3.62 & \textbf{9.8} \\

FDS-GS$^{*}$+ACT
& 0.771 & 23.45 & 0.317 & 6.14 & 13.4
& 0.755 & \textbf{22.67} & 0.252 & 3.62 & \textbf{9.8} \\

Taming-3DGS
& 0.712 & 23.88 & 0.341 & 6.14 & 13.6
& 0.749 & 22.33 & 0.267 & 3.62 & 10.5 \\

Taming-3DGS+ACT
& 0.756 & 24.26 & 0.306 & 6.14 & 13.8
& 0.764 & 22.59 & 0.253 & 3.62 & 10.4 \\

\textbf{SpecGS}
& \textbf{0.802} & \textbf{24.34} & \textbf{0.210}
& 6.14 & 11.8
& \textbf{0.820} & 22.56 & \textbf{0.206}
& 3.62 & 10.1 \\
\bottomrule
\end{tabular}%
}
\end{table*}

{
As shown in Tab.~\ref{tab:controlled_gaussian_budgets}, ACT improves
both baselines. SpecGS achieves the highest SSIM and lowest LPIPS
on both datasets and the highest PSNR on Mill-19, supporting
its quality--resource trade-off at matched Gaussian budgets.
}

\subsection{{
Analysis of Spatial Support Modulation}}
\label{subsec:support_modulation_controls}

{
We compare five configurations to distinguish the effects of
scale reparameterization, modulation regularization, and
frequency-dependent coupling.
(A) fixes $s_k=1$ while retaining optimization of the original scales;
(B) learns $s_k$ without the support regularizer;
(C) replaces the Gaussian-specific frequency weights in the
regularizer with the mean frequency score of the currently visible
Gaussians, shared uniformly across those Gaussians;
(D) uses the full frequency-weighted support module;
and (E) fixes $s_k=1$ and directly regularizes the effective scales.
The remaining components and optimization schedule are held fixed.
Results are averaged over Building, Rubble, Residence, and Sci-Art.
All experimental runs reported with memory usage above 24 GB
were conducted on NVIDIA A800 GPUs.
}

\begin{table}[t]
\centering
\small
\caption{{
Controlled analysis of spatial support modulation,
averaged over four scenes.
$N_{\mathrm{GS}}$ is in millions, memory is in GB,
and time is in minutes.
}}
\label{tab:support_modulation_controls}
\setlength{\tabcolsep}{4pt}
\resizebox{0.85\columnwidth}{!}{%
\begin{tabular}{lcccccc}
\toprule
Variant
& SSIM$\uparrow$
& PSNR$\uparrow$
& LPIPS$\downarrow$
& $N_{\mathrm{GS}}$
& Mem.$\downarrow$
& Time$\downarrow$ \\
\midrule
A: Fixed $s_k=1$
& 0.798 & 22.87 & 0.232 & 10.81 & $>24$ & 125 \\

B: Learnable modulation only
& 0.803 & 22.64 & 0.221 & 9.68 & $>24$ & 118 \\

C: Frequency-independent regularization
& 0.800 & 23.17 & 0.217 & 5.77 & 14.48 & 68 \\

\textbf{D: Full support module}
& \textbf{0.811} & \textbf{23.46} & \textbf{0.208}
& \textbf{4.88} & \textbf{10.92} & \textbf{45} \\

E: Direct effective-scale regularization
& 0.807 & 23.06 & 0.224 & 5.76 & 11.35 & 61 \\
\bottomrule
\end{tabular}%
}
\end{table}

{
Learning a multiplier alone does not reproduce the full module's
quality--efficiency trade-off. Uniform modulation regularization
and direct effective-scale regularization both reduce resource usage,
while frequency-conditioned modulation achieves the best quality
and resource results among the evaluated configurations.
}

{
The original Gaussian scales remain optimizable: the bounded
multiplier regulates scale optimization but does not impose a
hard bound on effective support.
}

{
A leftward shift of the scale distribution indicates more compact
Gaussians, while allocation values above one indicate a greater
share of Gaussian associations than covered area.
Together, these statistics compare primitive size and relative
capacity allocation across frequency regions.
}

\begin{table}[t]
\centering
\small
\caption{{
Geometric reconstruction evaluation averaged over Village
and College.
Precision, recall, and F1 are averaged separately across scenes.
SpecGS$^{*}$ denotes the 2DGS-based adaptation with normal regularization.
}}
\label{tab:geometry_village_college}
\setlength{\tabcolsep}{7pt}
{
\begin{tabular}{lccc}
\toprule
Method
& Precision$\uparrow$
& Recall$\uparrow$
& F1$\uparrow$ \\
\midrule
SuGaR
& 0.382 & 0.262 & 0.311 \\

2DGS
& \textbf{0.391} & 0.233 & 0.291 \\

SpecGS
& 0.319 & 0.201 & 0.247 \\

SpecGS$^{*}$
& 0.388 & \textbf{0.281} & \textbf{0.326} \\
\bottomrule
\end{tabular}
}
\end{table}

\subsection{{
Quantitative Evaluation of Reconstructed Geometry}}
\label{subsec:quantitative_geometry}

\begin{figure*}[t]
\centering
\includegraphics[width=\linewidth]{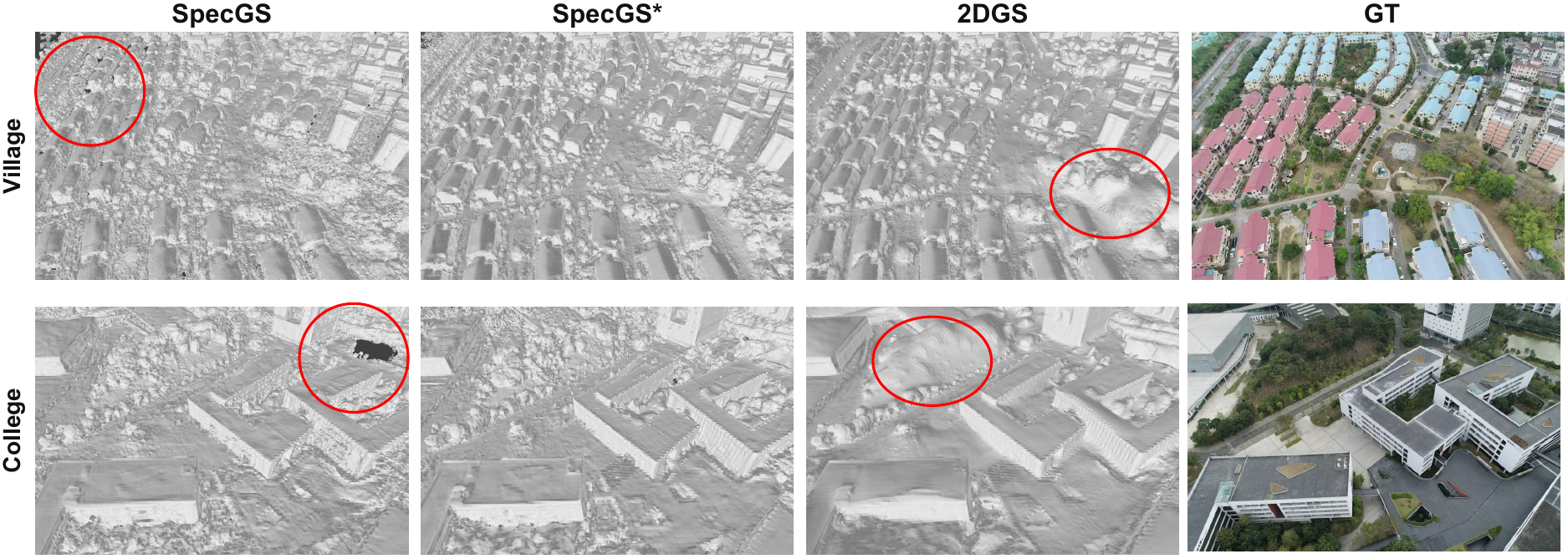}
\caption{{
Qualitative mesh reconstruction comparison on Village
and College.
From left to right: SpecGS, SpecGS$^{*}$, 2DGS, and the corresponding
ground-truth.
}}
\label{fig:village_college_mesh_comparison}
\end{figure*}

{
We complement rendered-image evaluation with geometric
precision, recall, and F1 scores on the Village and College
scenes from GauU-Scene.
We follow the geometric evaluation protocol of 2DGS,
applying the same evaluation settings to all compared methods.
Table~\ref{tab:geometry_village_college} reports the arithmetic
mean of each metric over the two scenes.
SpecGS$^{*}$ is a 2DGS-based adaptation of SpecGS that incorporates
normal regularization for geometric reconstruction.
Figure~\ref{fig:village_college_mesh_comparison} provides
corresponding qualitative mesh comparisons.
}

{
The 2DGS-based SpecGS$^{*}$ variant improves geometric reconstruction
over the original SpecGS and achieves the highest average recall
and F1 among the evaluated methods. 2DGS achieves the highest precision.
}

\subsection{{
Failure Cases and Hyperparameter Generalization}}
\label{subsec:failure_generalization}

\subsubsection{{
Sky and Distant Backgrounds on Sci-Art}}
\label{subsubsec:sciart_sky}

\begin{figure*}[t]
\centering
\includegraphics[width=\linewidth]{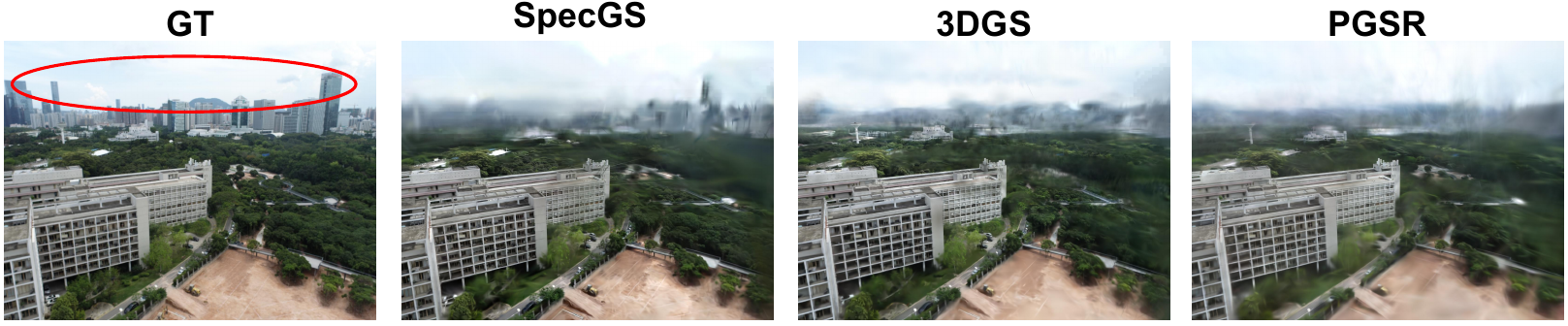}
\caption{{
Qualitative comparison on Sci-Art.
The red ellipse highlights the sky--building boundary and distant
skyline, where the rendered views exhibit blurred silhouettes
and loss of background detail.
}}
\label{fig:sciart_sky_failure}
\end{figure*}

{
Sci-Art remains challenging for SpecGS.
Fig.~\ref{fig:sciart_sky_failure} shows degradation around
distant buildings and the sky--building boundary.
Weak geometric constraints and ambiguous frequency responses in
these regions are possible contributing factors, although the
qualitative comparison does not isolate their individual effects.
}

{
We extend the core module ablations to four scenes in
Tab.~\ref{tab:ablation_core_modules}.
The full model achieves the best average quality and resource
results among the tested variants, supporting the usefulness
of its components beyond Sci-Art.
}

\begin{table*}[t]
\centering
\caption{
Controlled comparison with SSAGS~\citep{SSAGS} under the same CityGS~\citep{citygsv1} multi-GPU
training pipeline. ``L'' and ``S'' denote densification thresholds of
$0.00012$ and $0.00015$, respectively.
}
\label{tab:ssags_full}
\setlength{\tabcolsep}{4pt}
\resizebox{\textwidth}{!}{
\begin{tabular}{l ccc ccc ccc ccc}
\toprule
\multirow{2}{*}{Method}
& \multicolumn{3}{c}{Building}
& \multicolumn{3}{c}{Rubble}
& \multicolumn{3}{c}{Residence}
& \multicolumn{3}{c}{Sci-Art} \\
\cmidrule(lr){2-4}
\cmidrule(lr){5-7}
\cmidrule(lr){8-10}
\cmidrule(lr){11-13}
& PSNR$\uparrow$ & SSIM$\uparrow$ & LPIPS$\downarrow$
& PSNR$\uparrow$ & SSIM$\uparrow$ & LPIPS$\downarrow$
& PSNR$\uparrow$ & SSIM$\uparrow$ & LPIPS$\downarrow$
& PSNR$\uparrow$ & SSIM$\uparrow$ & LPIPS$\downarrow$ \\
\midrule

SSAGS+CityGS-L
& 22.86 & 0.778 & 0.225
& 27.35 & 0.843 & 0.189
& 23.46 & 0.840 & 0.194
& 25.94 & 0.890 & 0.170 \\

SpecGS+CityGS-L
& 23.11 & 0.815 & 0.204
& 27.43 & 0.841 & 0.185
& 23.35 & 0.844 & 0.192
& 24.14 & 0.871 & 0.182 \\

\midrule

SSAGS+CityGS-S
& 22.98 & 0.780 & 0.225
& 27.21 & 0.830 & 0.208
& 23.50 & 0.839 & 0.196
& 25.12 & 0.863 & 0.200 \\

SpecGS+CityGS-S
& 23.08 & 0.810 & 0.208
& 27.36 & 0.833 & 0.188
& 23.29 & 0.840 & 0.197
& 24.10 & 0.866 & 0.195 \\

\bottomrule
\end{tabular}
}
\end{table*}

\begin{table}[t]
\centering
\caption{
Controlled training-efficiency comparison on Rubble using the same
CityGS pipeline and $6\times$ NVIDIA A5000 GPUs.
}
\label{tab:ssags_efficiency}
\begin{tabular}{lcccc}
\toprule
Method
& PSNR$\uparrow$
& SSIM$\uparrow$
& LPIPS$\downarrow$
& Time$\downarrow$ \\
\midrule
SSAGS+CityGS
& 27.33 & 0.839 & 0.191 & 84 min \\
SpecGS+CityGS
& \textbf{27.43} & \textbf{0.841} & \textbf{0.185} & \textbf{21 min} \\
\bottomrule
\end{tabular}
\end{table}

\begin{figure}[t]
  \centering
  \includegraphics[width=0.95\columnwidth]{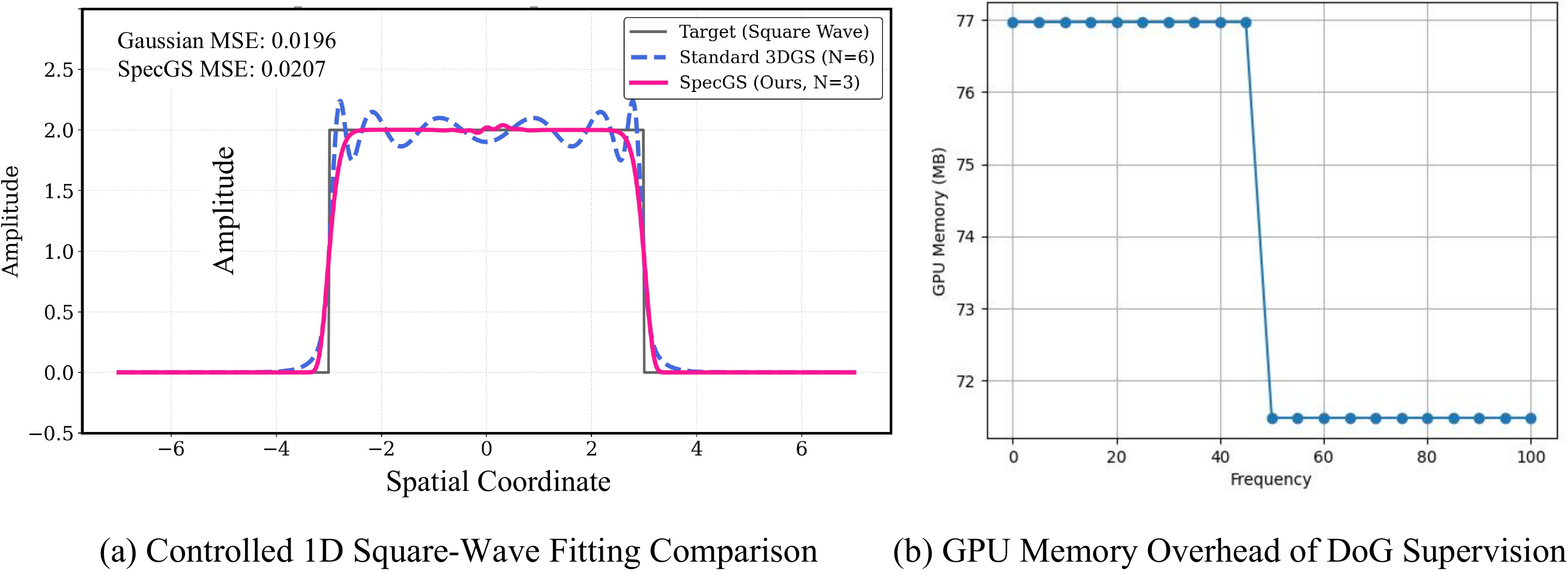}
  \vspace{-0.3em} 
\caption{
Controlled analysis of representation behavior and computational overhead.
(a) In the 1D square-wave fitting experiment, the SpecGS-inspired
formulation uses three components while achieving comparable fitting error
to a six-component standard Gaussian mixture.
(b) The DoG-based supervision introduces less than 80\,MB of additional
GPU memory throughout Stage~III, indicating negligible overhead relative
to the overall reconstruction pipeline.
}
\label{fig:representation_efficiency_overhead}

\end{figure}

\begin{table}[t]
\centering
\caption{Impact of frequency-guided supervision (DoG) on performance and efficiency.}
\label{tab:dog_fps}
\begin{tabular}{l c c c}
\toprule
Variant & PSNR $\uparrow$ & Mem (GB) $\downarrow$ & FPS $\uparrow$ \\
\midrule
w/o Freq-Guided Supervision & 22.15 & 10.92 & 107.23 \\
Ours                        & \textbf{22.62} & \textbf{10.82} & \textbf{111.17} \\
\bottomrule
\end{tabular}
\end{table}

\begin{figure*}[t]
\centering
\includegraphics[width=\linewidth]{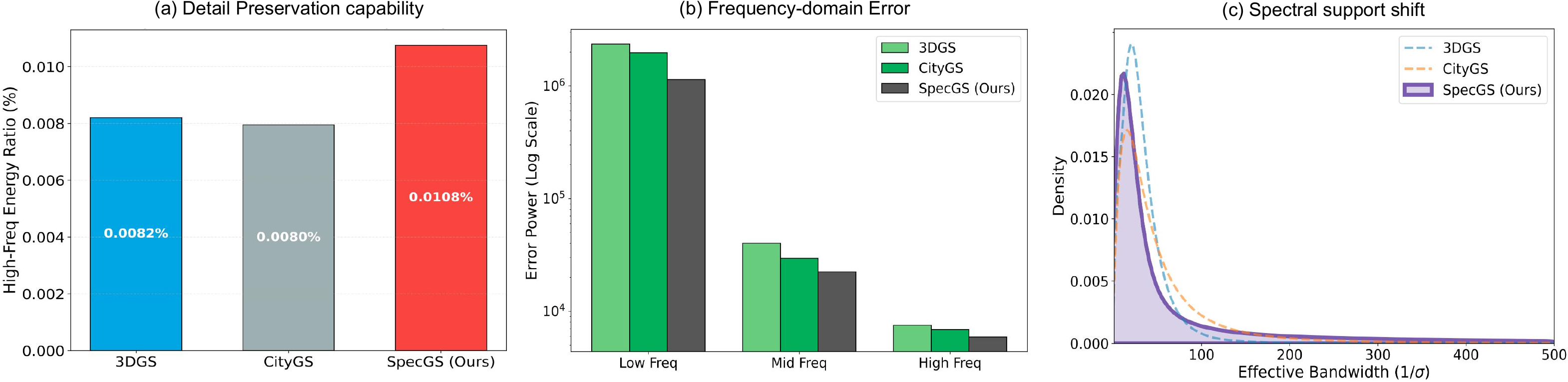}
\caption{
\textbf{Frequency-domain analysis of reconstruction fidelity.}
(a) Radially averaged spectral statistics show that SpecGS preserves
more high-frequency content in the reconstructed images.
(b) Frequency-domain reconstruction-error analysis indicates lower error
across frequency bands, particularly in the high-frequency regime.
(c) The distribution of effective Gaussian support shows that SpecGS
allocates a larger fraction of compact primitives to regions requiring
fine-scale reconstruction.
}
\label{fig:supfourier}
\end{figure*}

\section{Frequency-Spatial Support Coupled Gaussian Representation}
\label{sec:method_representation}

\subsection{Bounded Spatial-Support Control}
\label{sec:support_analysis}

The spatial-support mechanism in SpecGS provides a stable and bounded
multiplicative control over the effective extent of each Gaussian.
For Gaussian $G_k$, let
$\boldsymbol{\sigma}_k\in\mathbb{R}_{+}^{3}$
denote its original anisotropic scaling vector.
We introduce an optimizable latent variable
$\beta_k\in\mathbb{R}$ and define the support-control factor as
\begin{equation}
    s_k
    =
    2\,\operatorname{sigm}(\gamma\beta_k),
    \qquad
    \operatorname{sigm}(z)
    =
    \frac{1}{1+\exp(-z)},
    \label{eq:sup_support_control}
\end{equation}
where $\gamma>0$ controls the slope of the mapping.
The effective scaling vector is
\begin{equation}
    \tilde{\boldsymbol{\sigma}}_k
    =
    s_k\boldsymbol{\sigma}_k.
    \label{eq:sup_effective_scale}
\end{equation}

Since $\operatorname{sigm}(z)\in(0,1)$ for any finite $z$,
\begin{equation}
    0<s_k<2.
    \label{eq:sup_support_bound}
\end{equation}
When $\beta_k=0$,
\begin{equation}
    s_k
    =
    2\,\operatorname{sigm}(0)
    =
    1,
\end{equation}
so the additional support modulation is neutral and the effective scale
coincides with the original Gaussian scale.

The corresponding effective covariance is
\begin{equation}
    \widetilde{\boldsymbol{\Sigma}}_k
    =
    \mathbf{R}_k
    \widetilde{\mathbf{S}}_k
    \widetilde{\mathbf{S}}_k^{\top}
    \mathbf{R}_k^{\top},
    \qquad
    \widetilde{\mathbf{S}}_k
    =
    \operatorname{diag}
    (\tilde{\boldsymbol{\sigma}}_k).
    \label{eq:sup_effective_cov}
\end{equation}
where $\mathbf{R}_k$ and $\boldsymbol{\Sigma}_k$ denote the
rotation matrix and covariance matrix of the original Gaussian,
respectively.
Because $s_k$ is a positive scalar,
\begin{equation}
    \widetilde{\boldsymbol{\Sigma}}_k
    =
    s_k^2\boldsymbol{\Sigma}_k.
    \label{eq:sup_cov_relation}
\end{equation}
Thus, the support-control factor preserves the anisotropy and orientation
of the original Gaussian while modulating its overall spatial extent.

\paragraph{Smoothness and bounded sensitivity.}
The derivative of $s_k$ with respect to $\beta_k$ is
\begin{equation}
    \frac{\partial s_k}{\partial\beta_k}
    =
    2\gamma
    \operatorname{sigm}(\gamma\beta_k)
    \left[
        1-\operatorname{sigm}(\gamma\beta_k)
    \right].
    \label{eq:sup_support_gradient}
\end{equation}
Since
\begin{equation}
    \operatorname{sigm}(z)
    \left[
        1-\operatorname{sigm}(z)
    \right]
    \leq
    \frac{1}{4},
\end{equation}
we obtain
\begin{equation}
    0
    <
    \frac{\partial s_k}{\partial\beta_k}
    \leq
    \frac{\gamma}{2}.
    \label{eq:sup_lipschitz}
\end{equation}
Therefore, the mapping from $\beta_k$ to $s_k$ is smooth and globally
Lipschitz with constant $\gamma/2$.
This bounded derivative limits the sensitivity of the additional
multiplicative support-control factor to updates of $\beta_k$ and avoids
abrupt support modulation during optimization.

\begin{wrapfigure}{r}{0.52\columnwidth}
    \centering
    \includegraphics[width=\linewidth]{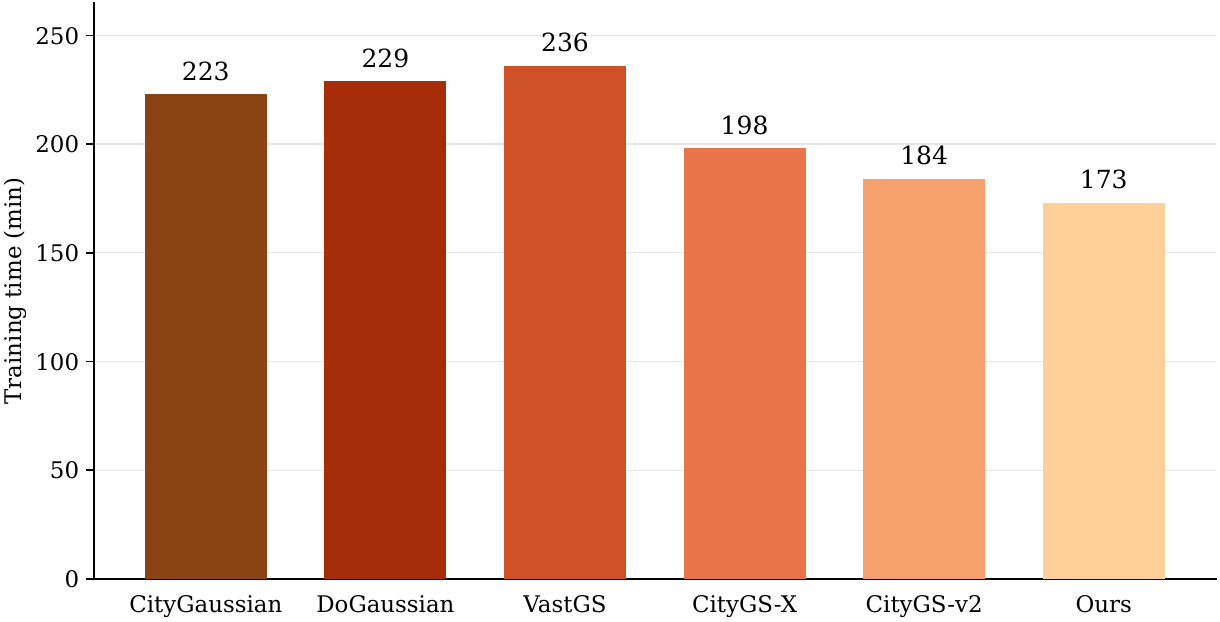}
    \caption{{
    Training time comparison on the Russian scene of GauU-Scene.
    Values are in minutes.
    }}
    \label{fig:russian_training_time}
\end{wrapfigure}

\subsection{Frequency-Conditioned Support Regularization}
\label{sec:support_coupling_analysis}

The Gaussian-level frequency score $f_k$ is a dynamically maintained
training statistic rather than an optimizable parameter.
SpecGS uses this statistic to condition the regularization applied to the
support-control factor:
\begin{equation}
    \mathcal{L}_{\mathrm{fs}}
    =
    \frac{1}{|\mathcal{V}_v|}
    \sum_{k\in\mathcal{V}_v}
    f_k\,\max(0,s_k-1),
    \label{eq:sup_lfs}
\end{equation}
where $\mathcal{V}_v$ denotes the set of Gaussians visible in the current
training view.

Gradients are not propagated through $f_k$.
For $s_k>1$,
\begin{equation}
    \frac{\partial\mathcal{L}_{\mathrm{fs}}}
         {\partial\beta_k}
    =
    \frac{f_k}{|\mathcal{V}_v|}
    \frac{\partial s_k}{\partial\beta_k}
    =
    \frac{2\gamma f_k}{|\mathcal{V}_v|}
    \operatorname{sigm}(\gamma\beta_k)
    \left[
        1-\operatorname{sigm}(\gamma\beta_k)
    \right],
    \label{eq:sup_lfs_gradient}
\end{equation}
whereas the contribution is zero for $s_k<1$.
At $s_k=1$, the standard subgradient convention applies.

Combining Eqs.~\ref{eq:sup_lipschitz} and
\ref{eq:sup_lfs_gradient} yields
\begin{equation}
    \left|
    \frac{\partial\mathcal{L}_{\mathrm{fs}}}
         {\partial\beta_k}
    \right|
    \leq
    \frac{\gamma f_k}
         {2|\mathcal{V}_v|}.
    \label{eq:sup_lfs_bound}
\end{equation}

Thus, stronger high-frequency evidence increases the penalty against
excessive support expansion while maintaining a bounded response with
respect to the additional support-control variable.
Importantly, Eq.~\ref{eq:sup_lfs} does not force high-frequency Gaussians
to shrink unconditionally.
The regularizer becomes active only when $s_k>1$.
The final effective support remains jointly determined by the standard
Gaussian scale, the reconstruction objective, and the additional
support-control factor.

\section{Frequency-Guided Capacity Allocation}
\label{sec:frequency_allocation_analysis}

\subsection{Monotonic Densification Priority}
\label{sec:densification_monotonicity}

In addition to regulating spatial support, the Gaussian-level frequency
score $f_k$ is used to prioritize primitive allocation during
densification.
Let $g_k$ denote the standard 3DGS densification signal and
$\tau_g>0$ its base threshold.
SpecGS defines the Gaussian-specific threshold
\begin{equation}
    \tau_k
    =
    \frac{\tau_g}{1+\eta f_k},
    \label{eq:sup_densification_threshold}
\end{equation}
where $\eta\geq0$ controls the strength of frequency guidance.

Its dependence on $f_k$ is monotonic:
\begin{equation}
    \frac{\partial\tau_k}{\partial f_k}
    =
    -\frac{\eta\tau_g}
    {(1+\eta f_k)^2}
    \leq0.
    \label{eq:sup_threshold_derivative}
\end{equation}
Therefore, increasing high-frequency evidence never increases the
densification threshold.
For $\eta>0$, Gaussians associated with larger $f_k$ receive lower
thresholds and are consequently more likely to satisfy
\begin{equation}
    g_k>\tau_k.
    \label{eq:sup_densification_condition}
\end{equation}

Equivalently,
\begin{equation}
    g_k(1+\eta f_k)>\tau_g.
    \label{eq:sup_weighted_densification}
\end{equation}
This expression makes clear that $f_k$ reweights the allocation priority
of the standard densification signal rather than replacing it.

When $f_k$ is small, $\tau_k$ remains close to the standard threshold
$\tau_g$.
When $f_k$ is larger, the threshold decreases and the corresponding
Gaussian receives higher densification priority.
Thus, the adaptive threshold biases additional representation capacity
toward regions associated with stronger high-frequency evidence.

Importantly, Eq.~\ref{eq:sup_densification_threshold} does not directly
suppress standard densification in smooth regions.
The reduction in the total Gaussian count observed in our experiments is
therefore an empirical outcome of the complete coupled optimization,
including coarse-to-fine training, support regulation, and
frequency-guided densification, rather than a direct mathematical
consequence of the adaptive threshold alone.

\subsection{Separation of Allocation and Primitive Generation}
\label{sec:allocation_geometry_separation}

The frequency-guided rule affects only the selection priority of Gaussian
primitives.
Once a Gaussian is selected, SpecGS follows the standard 3DGS
densification procedure for primitive generation.
In particular, $f_k$ does not determine the displacement, orientation,
scale, or other geometric parameters of newly generated Gaussians.

The overall information flow is
\begin{equation}
    \mathcal{M}_v
    \longrightarrow
    \hat{f}_{k,v}^{(t)}
    \longrightarrow
    f_k^{(t)}
    \longrightarrow
    \left\{
        \mathcal{L}_{\mathrm{fs}},
        \tau_k
    \right\}.
    \label{eq:sup_frequency_flow}
\end{equation}

Here, $\mathcal{M}_v$ is the image-space DoG evidence map,
$\hat{f}_{k,v}^{(t)}$ is the current-view Gaussian-level estimate,
and $f_k^{(t)}$ is its temporally accumulated statistic.

This formulation separates the roles of frequency evidence and Gaussian
geometry.
Image-space DoG responses provide local high-frequency evidence;
$f_k$ aggregates this evidence at the Gaussian level; and the resulting
statistic conditions support regulation and densification priority.
The underlying Gaussian rendering and primitive-generation mechanisms
remain unchanged from standard 3DGS.

Consequently, SpecGS does not improve reconstruction by introducing an
additional oscillatory rendering parameter into each Gaussian.
Instead, it improves capacity allocation by directing support regulation
and additional primitives toward regions associated with stronger
high-frequency evidence.

\section{DoG-Based Frequency Evidence and Supervision}
\label{sec:Frequency-Guided}

During Stage~III, SpecGS uses a Difference-of-Gaussians (DoG) response
to extract image-space evidence associated with edges, boundaries, and
fine-scale textures. The same evidence map serves two purposes:
(i) it provides the image-space observations from which the
Gaussian-level frequency statistic $f_k$ is estimated, and
(ii) it weights the reconstruction residual in the
frequency-guided supervision term.
Let $\mathbf{I}_v$ denote the ground-truth image of the current
training view $v$.
We compute the DoG response using two Gaussian filters with bandwidths
$\kappa_1$ and $\kappa_2$, where
$\kappa_2=2\kappa_1$.
The difference response is converted into a scalar image-space response
and normalized by its maximum value to obtain the evidence map
$\mathcal{M}_v$.
Thus,
$\mathcal{M}_v(\mathbf{u})\in[0,1]$,
where $\mathbf{u}$ indexes image pixels, and larger values indicate
stronger local variation under the current DoG bandwidth.

\paragraph{Stage-III bandwidth schedule.}
The DoG bandwidth is varied only during Stage~III.
Let $t_{\mathrm{prog}}\in[0,1]$ denote the normalized progress within
Stage~III. We employ a triangular schedule: the bandwidth gradually
increases during the first half of Stage~III and decreases during the
second half. This schedule provides a smooth transition across
different detail scales during full-resolution refinement.
Importantly, $t_{\mathrm{prog}}$ is a global Stage-III progress variable
and is completely independent of the Gaussian-level statistic $f_k$.

The transition is fixed at the midpoint of Stage~III.
As reported in the main paper, varying this transition point between
45\% and 55\% produces only minor changes in reconstruction quality and
Gaussian count, indicating that the method is not sensitive to the exact
transition location.

\paragraph{Gaussian-level evidence aggregation.}
For each visible Gaussian $G_k$, the DoG response is aggregated using its
image-space rendering contribution:
\begin{equation}
    \hat{f}_{k,v}^{(t)}
    =
    \frac{
    \sum_{\mathbf{u}}
    \operatorname{sg}
    \left(
    w_{k,\mathbf{u},v}^{(t)}
    \right)
    \mathcal{M}_v(\mathbf{u})
    }{
    \sum_{\mathbf{u}}
    \operatorname{sg}
    \left(
    w_{k,\mathbf{u},v}^{(t)}
    \right)
    + \epsilon
    },
    \label{eq:sup_view_frequency}
\end{equation}
where $w_{k,\mathbf{u},v}^{(t)}\geq0$ denotes the contribution of
Gaussian $G_k$ to pixel $\mathbf{u}$ in the current view and
$\operatorname{sg}(\cdot)$ denotes the stop-gradient operator.
The estimate is accumulated over training observations using the EMA
defined in the main paper:
\begin{equation}
    f_k^{(t)}
    =
    (1-\rho_f)f_k^{(t-1)}
    +
    \rho_f\hat{f}_{k,v}^{(t)}.
    \label{eq:sup_frequency_ema}
\end{equation}
where $\rho_f\in(0,1]$ denotes the EMA update rate.
With a non-negative initialization $f_k^{(0)}\geq0$, the non-negative
DoG evidence and rendering contributions ensure that
$f_k^{(t)}\geq0$ throughout training.
Therefore, $f_k$ is not an optimizable frequency parameter.
It is a Gaussian-level statistic derived from image-space DoG evidence
and is subsequently used to condition spatial-support regularization and
densification priority.

\paragraph{Frequency-guided reconstruction.}
The same image-space evidence map is also used to emphasize reconstruction
errors in regions containing stronger local detail:
\begin{equation}
    \mathcal{L}_{\mathrm{freq}}
    =
    \left\|
    \mathcal{M}_v
    \odot
    \left(
    \mathbf{I}_{\mathrm{ren},v}
    -
    \mathbf{I}_v
    \right)
    \right\|_1,
    \label{eq:sup_frequency_loss}
\end{equation}
where $\mathbf{I}_{\mathrm{ren},v}$ denotes the rendered image and
$\odot$ denotes element-wise multiplication.
Thus, the DoG response does not introduce a new rendering parameter;
instead, it provides a shared image-space signal for both Gaussian-level
capacity allocation and high-frequency reconstruction supervision.

\begin{table}[ht]
\centering
\caption{
Performance comparison on GauU-Scene.
GS(M): number of Gaussians in millions; Size: model size in GB;
Mem: GPU memory consumption in GB.
Methods marked with * use multi-GPU training.
Best results for each metric are highlighted in bold.
}
\label{tab:comparison}
\begin{tabular}{cccccccc}
\toprule
\textbf{Scene} & \textbf{Method} & \textbf{PSNR (dB)} & \textbf{GS (M)} & \textbf{Size (GB)} & \textbf{Mem (GB)} & \textbf{Time (min)} & \textbf{FPS} \\
\midrule
\multirow{4}{*}{Russian} 
& CityGaussian* & 24.21 & 14.10 & 2.78 & $>$24 & 223 & \textbf{52.2} \\
& 3DGS & 24.08 & 12.94 & 2.55 & $>$24 & 185 & 47.7 \\
& CityGS-v2* & 23.89 & \textbf{6.97} & \textbf{0.38} & \textbf{14.35} & 184 & 33.3 \\
& Ours & \textbf{24.34} & 9.41 & 1.17 & 17.09 & \textbf{173} & {49.5} \\
\midrule
\multirow{4}{*}{Village} 
& CityGaussian* & 25.57 & 13.40 & 3.05 & $>$24 & 140 & \textbf{48.6} \\
& 3DGS & 25.63 & 12.30 & 2.85 & $>$24 & 74 & 46.5 \\
& CityGS-v2* & 25.25 & 4.64 & \textbf{0.63} & 15.89 & 78 & 30.7 \\
& Ours & \textbf{25.76} & \textbf{3.21} & {0.76} & \textbf{14.93} & \textbf{67} & {47.9} \\
\bottomrule
\end{tabular}
\end{table}

\begin{table}[t]
\centering
\caption{
Comparison with FDS-GS on the Rubble scene.
GPU memory denotes the peak memory measured in the corresponding experiment.
}
\label{tab:fdsgs}
\begin{tabular}{lcccc}
\toprule
Method & PSNR$\uparrow$ & SSIM$\uparrow$ & LPIPS$\downarrow$
& Mem (GB)$\downarrow$ \\
\midrule
FDS-GS & 25.12 & 0.729 & 0.301 & $>$30 \\
SpecGS & \textbf{25.85} & \textbf{0.801} & \textbf{0.210}
& \textbf{11.45} \\
\bottomrule
\end{tabular}
\end{table}

\begin{table*}[t]
\centering
\caption{Quantitative comparisons on the Mip-NeRF360~\citep{mip} and Tanks and Temples datasets~\citep{TNT}. For baselines marked with $\dagger$ we enable only those contributions that do not affect quality.}
\resizebox{\linewidth}{!}{
\begin{tabular}{lcccccccccc}
\toprule
\multirow{2}{*}{Method} & \multicolumn{5}{c}{Mip-NeRF360} & \multicolumn{5}{c}{Tanks and Temples} \\
\cmidrule(lr){2-6} \cmidrule(lr){7-11}
& PSNR $\uparrow$ & SSIM $\uparrow$ & LPIPS $\downarrow$ & VRAM $\downarrow$ & \#Gs $\downarrow$ & PSNR $\uparrow$ & SSIM $\uparrow$ & LPIPS $\downarrow$ & VRAM $\downarrow$ & \#Gs $\downarrow$ \\
\midrule

3DGS  & 27.53 & 0.815 & 0.256 & 8.8GiB & 2.74M & 23.77 & 0.852 & 0.204 & 4.7GiB & 1.57M \\

2DGS  & 27.41 & 0.804 & 0.267 & 9.2GiB & 2.84M & 23.62 & 0.845 & 0.217 & 5.4GiB & 1.61M \\

Taming-3DGS $\dagger$& 27.53 & 0.815 & 0.256 & 8.9GiB & 2.73M & 23.78 & 0.852 & 0.203 & 4.9GiB & 1.57M \\

GES & 26.91 & 0.794 & \textbf{0.250} & 6.2GiB & 2.34M & 23.14 & 0.841 & \textbf{0.183} & 3.4GiB & 1.43M \\

Ours & \textbf{27.62} & \textbf{0.819} & 0.258 & \textbf{5.3GiB} & \textbf{1.91M} & \textbf{24.92} & \textbf{0.897} & 0.185 & \textbf{3.1GiB} & \textbf{0.98M} \\

\bottomrule
\end{tabular}
}
\label{tab:quantitative_comparison}
\end{table*}

\section{Controlled 1D Signal-Fitting Study}
\label{sec:1d_simulation}

\subsection{Purpose and Scope}
\label{subsec:objective_1d}

We conduct a controlled one-dimensional signal-fitting study to examine
how different localized basis families behave under limited component
budgets.
The goal of this experiment is to provide empirical motivation for
adaptive representation allocation in signals with spatially varying
complexity, rather than to reproduce the complete 3D SpecGS pipeline.

In particular, the SpecGS-inspired basis used in this study is a
diagnostic 1D representation designed to expose the potential benefit of
localized frequency adaptation.
It should not be interpreted as the rendering primitive used by SpecGS
in 3D.
The full 3D method retains standard Gaussian primitives and instead uses
image-space high-frequency evidence to regulate spatial support and
densification priority.

We evaluate signals ranging from smooth profiles to sharp transitions
and localized oscillations.
This controlled setting allows us to investigate whether adaptive
localized representations can achieve lower fitting error or comparable
accuracy with fewer components when the target contains substantial
high-frequency structure.

\subsection{Experimental Setup}
\label{subsec:setup_1d}

All experiments are implemented in PyTorch using gradient-based
optimization.
The signal domain is $x\in[-8,8]$ and is discretized into
$M=500$ uniformly spaced samples.
Each representation is evaluated using component budgets
$N\in\{5,10,15,20\}$.
Training proceeds for up to $2{,}000$ iterations, with early stopping
when the Mean Squared Error (MSE) falls below $10^{-5}$.

Given a target signal $y(x)$ and its approximation $\hat{y}(x)$,
the fitting objective is
\begin{equation}
    \mathcal{L}_{\mathrm{fit}}
    =
    \frac{1}{M}
    \sum_{m=1}^{M}
    \left(
        \hat{y}(x_m)-y(x_m)
    \right)^2.
    \label{eq:toy_fit_loss}
\end{equation}

All compared representations follow the same sampling domain,
optimization budget, and convergence criterion.
Therefore, the study focuses on their relative fitting behavior under
controlled component budgets.
In addition to the above component-budget sweep, we conduct a separate
illustrative square-wave experiment comparing three SpecGS-inspired
components with six standard Gaussian components, as shown in
Fig.~\ref{fig:representation_efficiency_overhead}(a).
This auxiliary experiment is used only to illustrate fitting behavior
under different component counts.

\subsection{Target Signals}
\label{subsec:signals}

We consider six representative signals spanning different levels of
smoothness and spectral complexity.
To avoid confusion with the Gaussian scale
$\boldsymbol{\sigma}_k$ used in the 3D formulation, we denote the
characteristic signal width by $W$, with $W=6$.

\paragraph{Square signal.}
\begin{equation}
    y_{\mathrm{sq}}(x)
    =
    \begin{cases}
        1, & |x|<W/2,\\
        0, & \text{otherwise}.
    \end{cases}
\end{equation}
This signal contains two sharp discontinuities and therefore exhibits
slow spectral decay.

\paragraph{Triangle signal.}
\begin{equation}
    y_{\mathrm{tri}}(x)
    =
    \begin{cases}
        W/2-|x|, & |x|<W/2,\\
        0, & \text{otherwise}.
    \end{cases}
\end{equation}
The triangle signal is piecewise linear and is smoother than the square
signal while retaining localized boundary transitions.

\paragraph{Parabolic signal.}
\begin{equation}
    y_{\mathrm{par}}(x)
    =
    \begin{cases}
        (W/2)^2-x^2, & |x|<W/2,\\
        0, & \text{otherwise}.
    \end{cases}
\end{equation}

\paragraph{Half-sinusoid signal.}
\begin{equation}
    y_{\mathrm{hs}}(x)
    =
    \begin{cases}
        \sin\!\left(
            \pi\frac{x+W/2}{W}
        \right),
        & |x|<W/2,\\
        0, & \text{otherwise}.
    \end{cases}
\end{equation}

\paragraph{Gaussian signal.}
\begin{equation}
    y_{\mathrm{gau}}(x)
    =
    \exp\!\left(
        -\frac{x^2}{2(W/3)^2}
    \right).
\end{equation}

\paragraph{Oscillatory signal.}
\begin{equation}
    y_{\mathrm{osc}}(x)
    =
    \begin{cases}
        \sin\!\left(\frac{4\pi x}{W}\right)
        \exp\!\left(-\frac{x^2}{8}\right),
        & |x|<W/2,\\
        0, & \text{otherwise}.
    \end{cases}
\end{equation}

Together, these targets cover smooth, piecewise-smooth, discontinuous,
and oscillatory signal structures.

\subsection{Compared 1D Representations}
\label{subsec:models}

We compare several localized mixture representations with different
spatial and spectral behaviors.
For clarity, the notation in this section is independent of the
Gaussian-level frequency statistic $f_k$ used by the full 3D SpecGS
method.

\paragraph{Gaussian Mixture Model.}
A Gaussian mixture with $N$ components is written as
\begin{equation}
    g_{\mathrm{GMM}}(x)
    =
    \sum_{i=1}^{N}
    w_i
    \exp\!\left(
        -\frac{(x-\mu_i)^2}{2r_i^2}
    \right),
    \label{eq:toy_gmm}
\end{equation}
where $\mu_i$, $r_i$, and $w_i$ denote the component center, width,
and weight, respectively.

\paragraph{Difference of Gaussians.}
The DoG representation is
\begin{equation}
    g_{\mathrm{DoG}}(x)
    =
    \sum_{i=1}^{N}
    w_i
    \left[
        \exp\!\left(
            -\frac{(x-\mu_i)^2}{2r_{i,1}^2}
        \right)
        -
        \exp\!\left(
            -\frac{(x-\mu_i)^2}{2r_{i,2}^2}
        \right)
    \right].
    \label{eq:toy_dog}
\end{equation}

\paragraph{Generalized Exponential Family.}
The generalized exponential representation introduces a shape exponent
$p_i$:
\begin{equation}
    g_{\mathrm{GEF}}(x)
    =
    \sum_{i=1}^{N}
    w_i
    \exp\!\left(
        -\frac{|x-\mu_i|^{p_i}}{2r_i^2}
    \right),
    \label{eq:toy_gef}
\end{equation}
where $p_i$ controls the decay profile of each localized basis.

\paragraph{Laplacian of Gaussian.}
The LoG mixture is written as
\begin{equation}
    g_{\mathrm{LoG}}(x)
    =
    \sum_{i=1}^{N}
    w_i
    \left(
        1-\frac{(x-\mu_i)^2}{r_i^2}
    \right)
    \exp\!\left(
        -\frac{(x-\mu_i)^2}{2r_i^2}
    \right).
    \label{eq:toy_log}
\end{equation}

\paragraph{SpecGS-inspired localized basis.}
For the controlled diagnostic study, we additionally consider a
localized Gaussian envelope equipped with an adaptive oscillatory
component:
\begin{equation}
    g_{\mathrm{SI}}(x)
    =
    \sum_{i=1}^{N}
    w_i
    \exp\!\left(
        -\frac{(x-\mu_i)^2}{2\tilde{r}_i^2}
    \right)
    A_i
    \cos\!\left(
        2\pi\nu_i d_i(x-\mu_i)+\varphi_i
    \right),
    \label{eq:toy_specgs_inspired}
\end{equation}
where $\nu_i$ denotes the oscillation frequency used only in this
one-dimensional experiment, $A_i$ and $\varphi_i$ denote amplitude and
phase, and $d_i$ is the 1D directional factor used in the original
simulation.

The adaptive spatial width is
\begin{equation}
    \tilde{r}_i
    =
    \frac{r_i}{q_i},
    \qquad
    q_i
    =
    1+\operatorname{softplus}(b_i),
    \label{eq:toy_adaptive_width}
\end{equation}
where $b_i$ is a toy-specific shape variable.

We emphasize that the symbols
$\nu_i$, $q_i$, and $b_i$ are used only for this diagnostic 1D
representation.
They are intentionally distinct from the 3D quantities
$f_k$, $s_k$, and $\beta_k$ in the full SpecGS formulation.
Moreover, Eq.~\ref{eq:toy_specgs_inspired} is not the rendering
primitive of the proposed 3D method.
Its role is solely to provide a controlled reference for studying how
localized adaptive bases behave on signals with different frequency
content.

\subsection{Evaluation Protocol}
\label{subsec:metrics}

We evaluate fitting accuracy primarily using MSE. Optimization is performed using MSE throughout the controlled study,
while Fig.~\ref{fig:sup_signal} additionally reports MAE as a
complementary visualization metric.
For each target signal and component budget, the final reconstruction
error is computed using Eq.~\ref{eq:toy_fit_loss}.
The experiments therefore reveal how efficiently different localized
basis families approximate signals of varying complexity under the same
component budget.

Of particular interest are the square and oscillatory signals, where
sharp transitions or localized oscillations create strongly non-uniform
representation demands.
Smooth signals such as the Gaussian and parabolic targets serve as
complementary cases in which additional spectral flexibility is less
critical.

Importantly, these experiments do not establish that the full 3D SpecGS
method uses a more expressive rendering primitive.
Instead, they provide empirical evidence for the broader design
motivation that representation capacity should adapt to local signal
complexity rather than being allocated uniformly.

\subsection{Results and Discussion}
\label{subsec:toy_results}

\begin{figure*}[t]
\centering
\includegraphics[width=\linewidth]{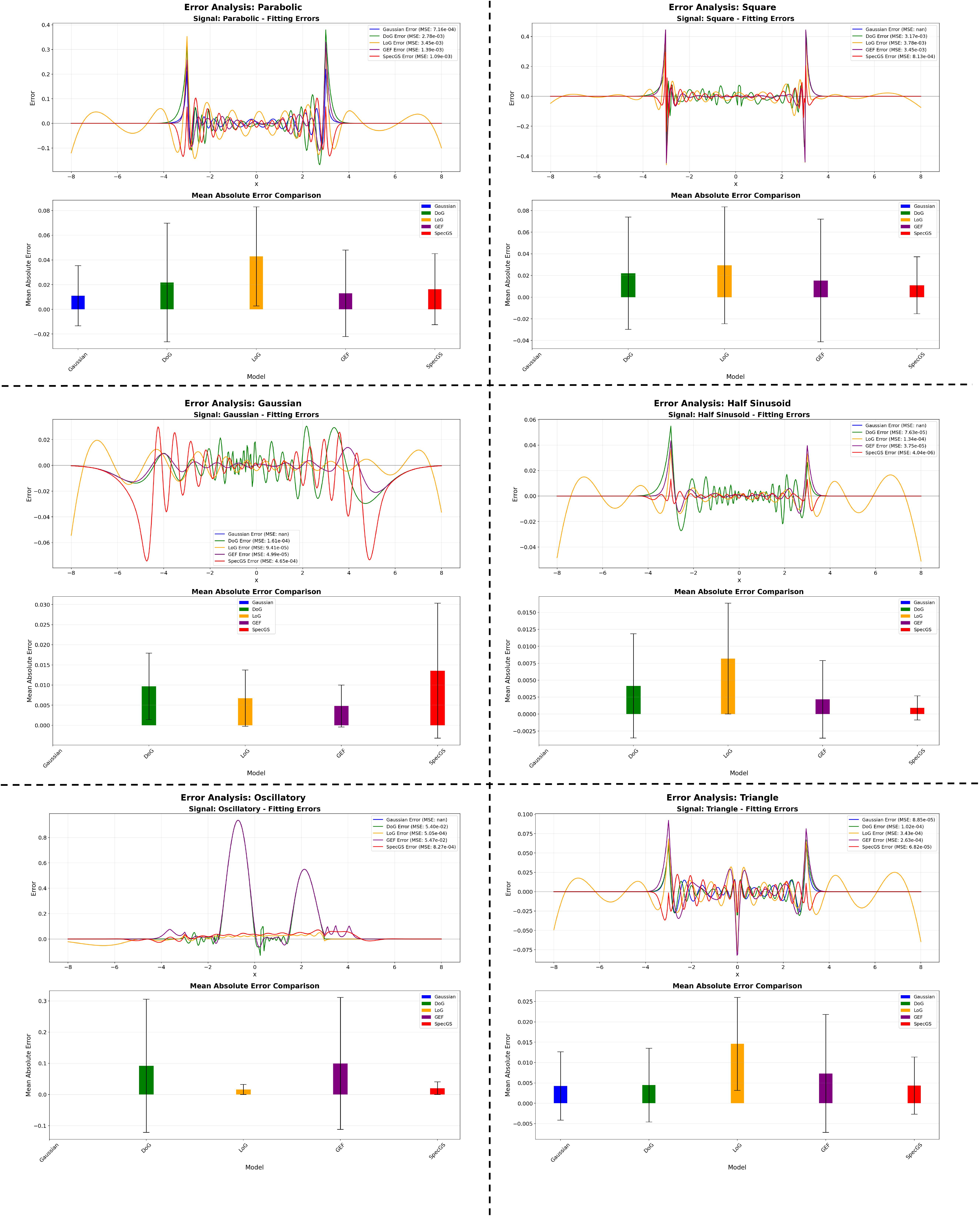}
\caption{Numerical simulation results of different mixture-based representations are presented, demonstrating fitting performance on
both high-frequency and low-frequency signals via Mean Absolute Error (MAE) comparisons; NaN indicates fitting
failure.}
\label{fig:sup_signal}
\end{figure*}

\begin{figure*}[t]
\centering
\includegraphics[width=\linewidth]{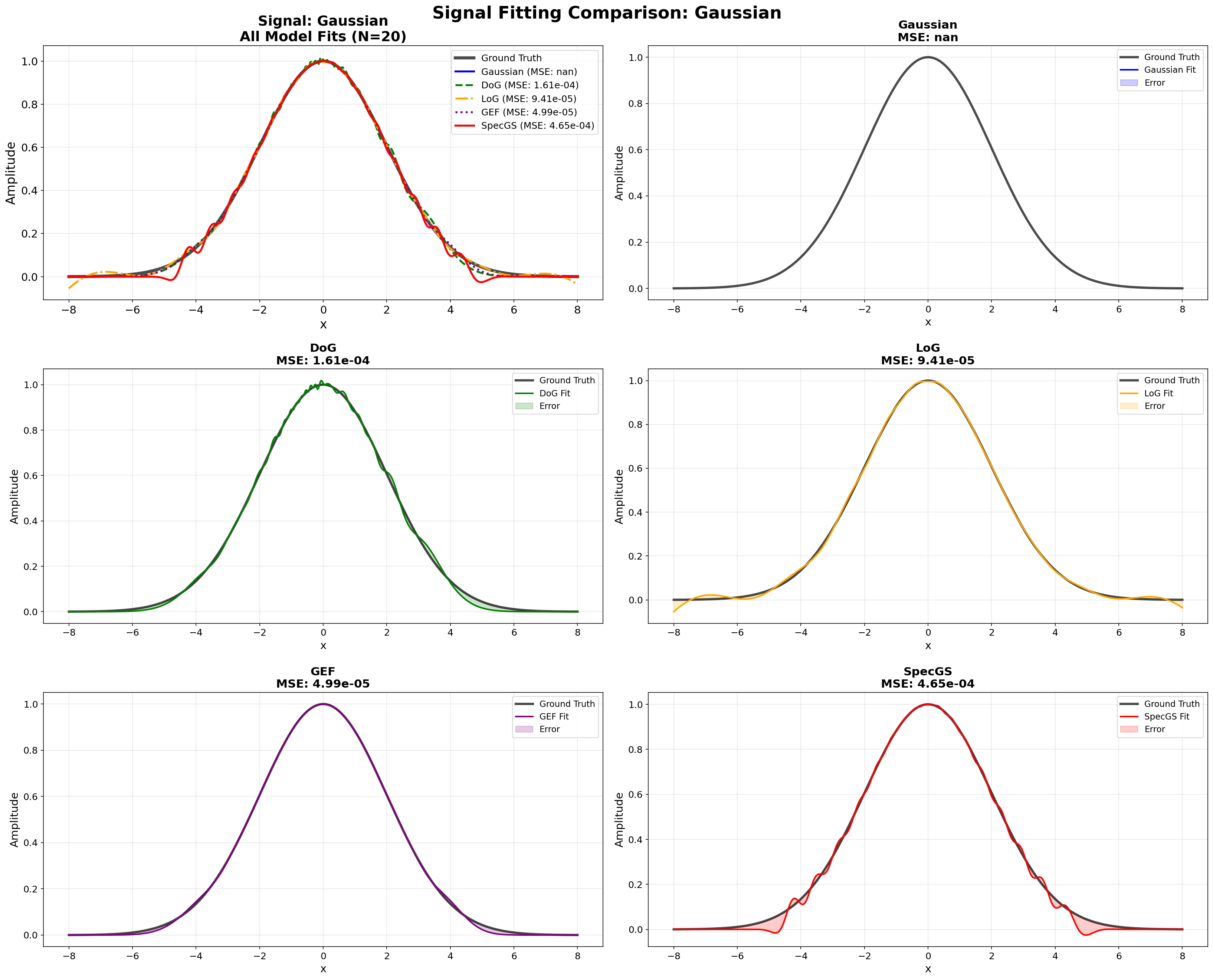}
\caption{Numerical simulation results of different mixture-based representations are presented, demonstrating fitting performance on
Gaussian signals via MSE comparisons; NaN indicates fitting
failure.}
\label{fig:sup_signal1}
\end{figure*}

\begin{figure*}[t]
\centering
\includegraphics[width=\linewidth]{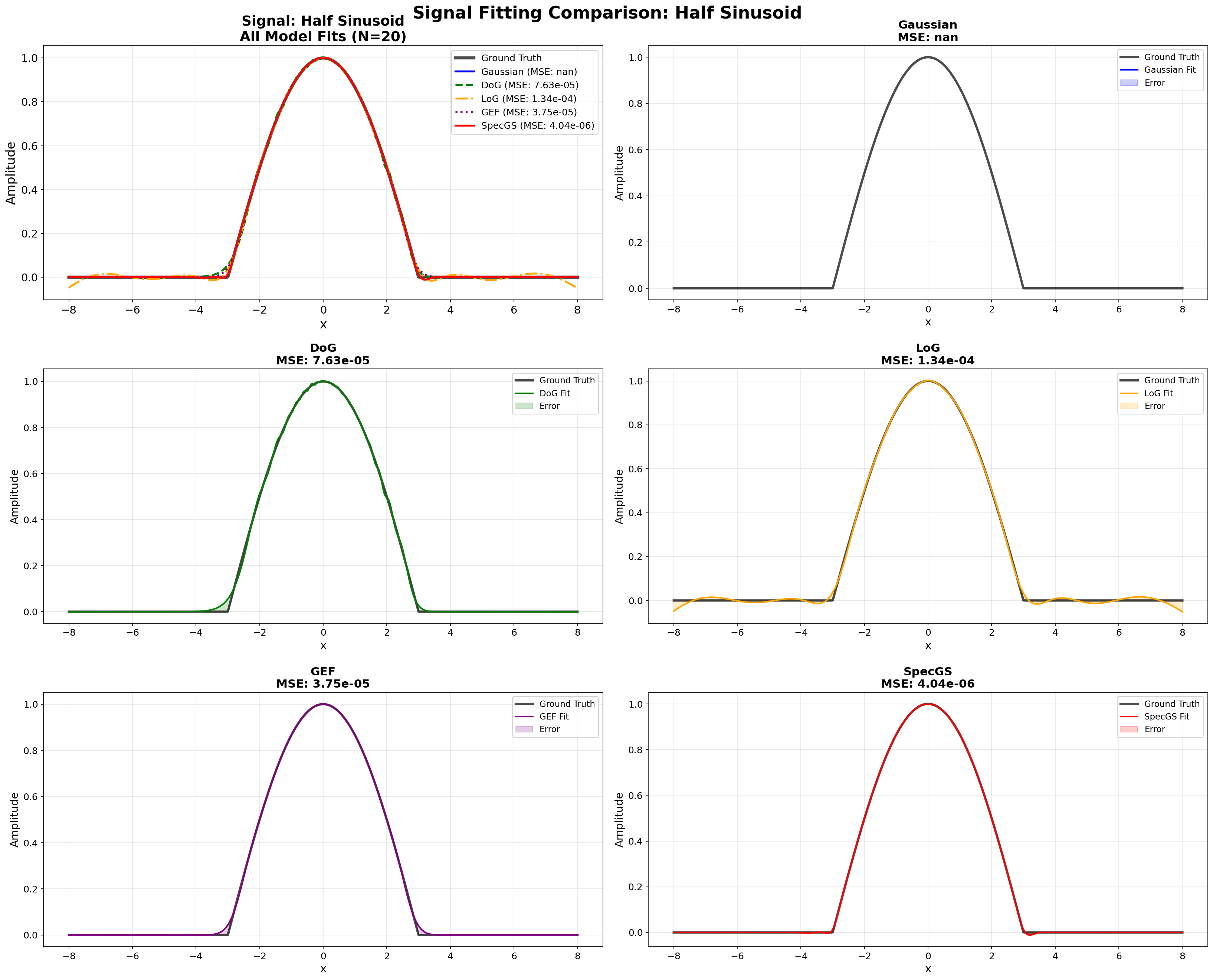}
\caption{Numerical simulation results of different mixture-based representations are presented, demonstrating fitting performance on
Half Sinusoid signals via MSE comparisons; NaN indicates fitting
failure.}
\label{fig:sup_signal2}
\end{figure*}

\begin{figure*}[t]
\centering
\includegraphics[width=\linewidth]{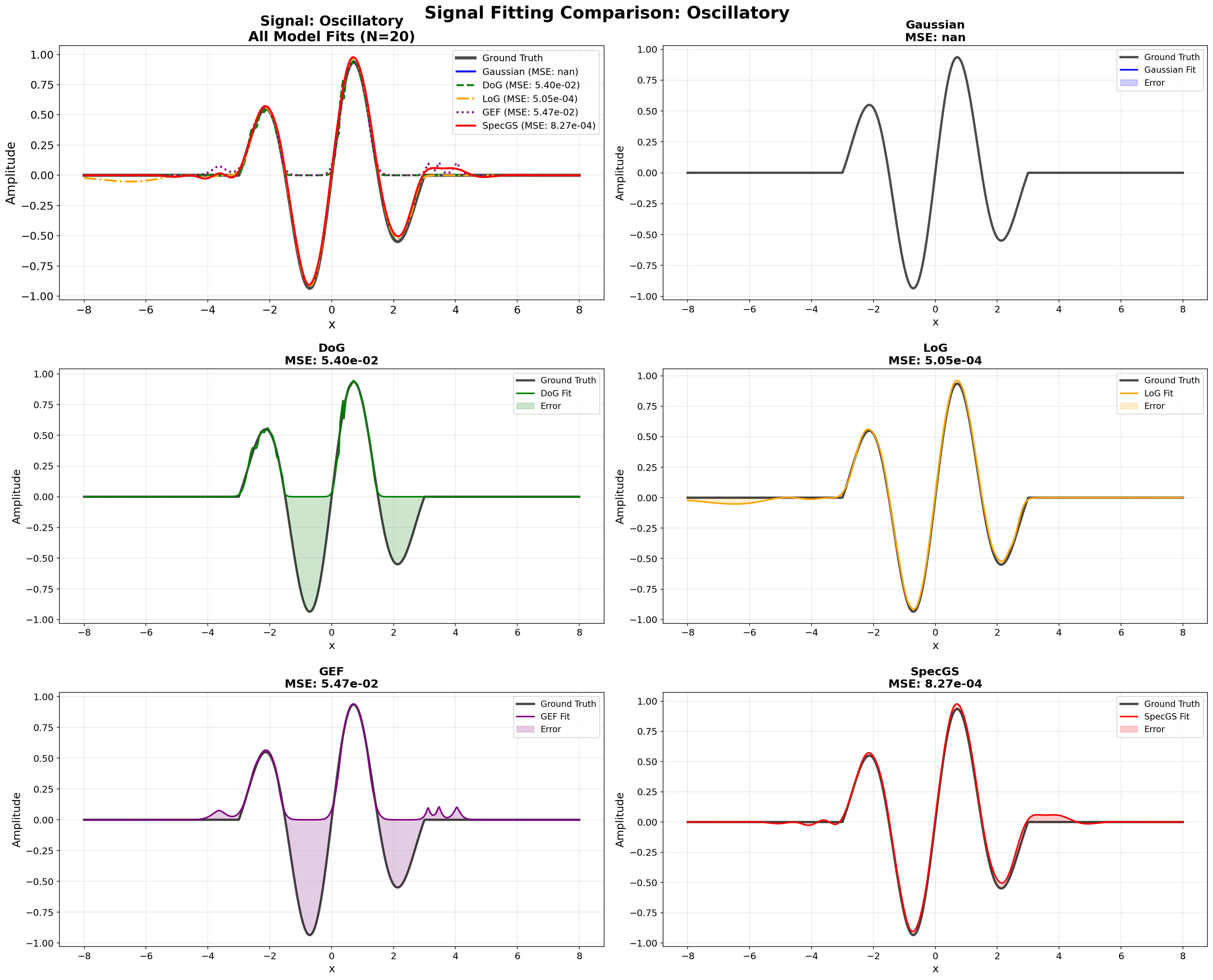}
\caption{Numerical simulation results of different mixture-based representations are presented, demonstrating fitting performance on
Oscillatory signals via MSE comparisons; NaN indicates fitting
failure.}
\label{fig:sup_signal3}
\end{figure*}

\begin{figure*}[t]
\centering
\includegraphics[width=\linewidth]{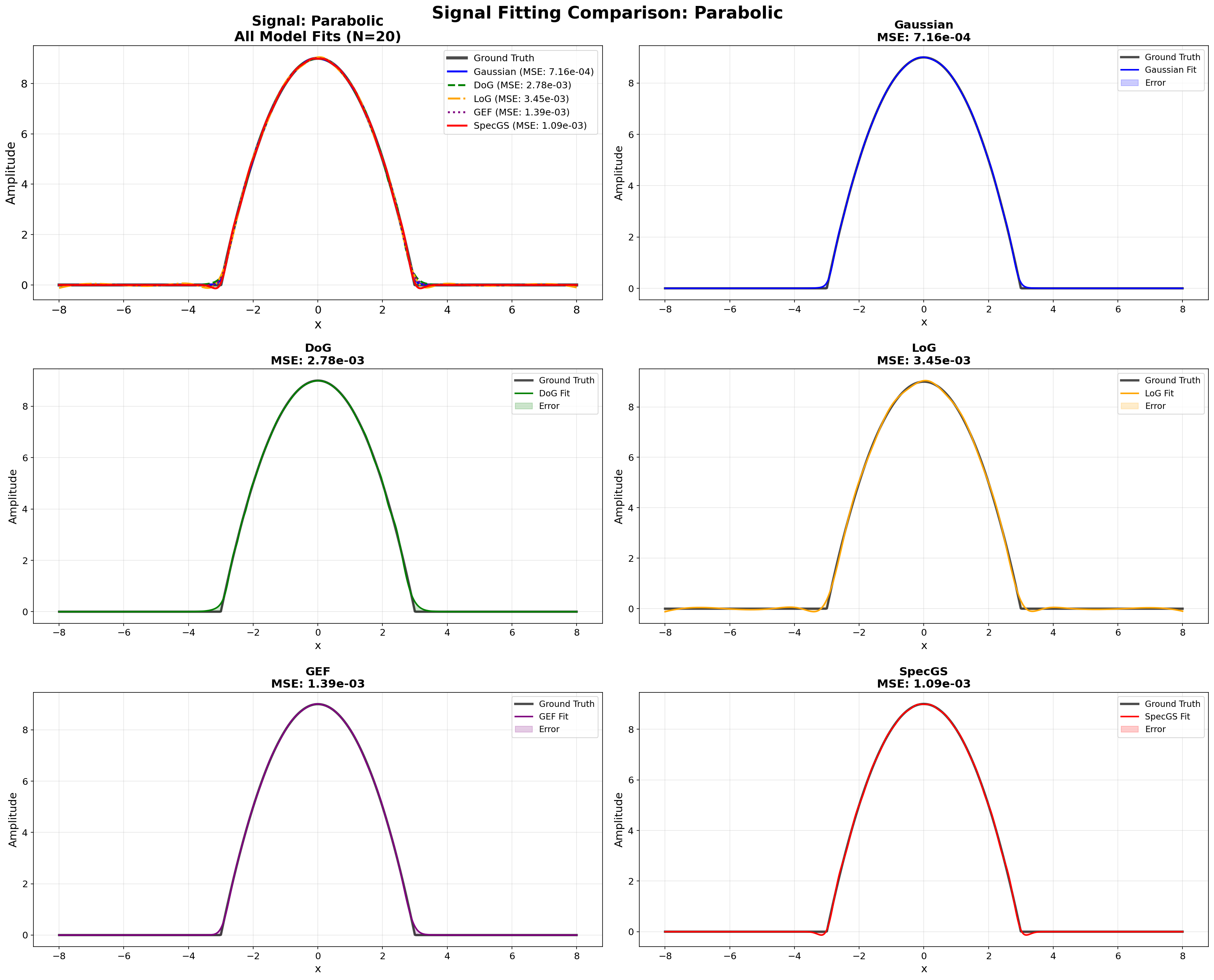}
\caption{Numerical simulation results of different mixture-based representations are presented, demonstrating fitting performance on
Parabolic signals via MSE comparisons; NaN indicates fitting
failure.}
\label{fig:sup_signal4}
\end{figure*}

\begin{figure*}[t]
\centering
\includegraphics[width=\linewidth]{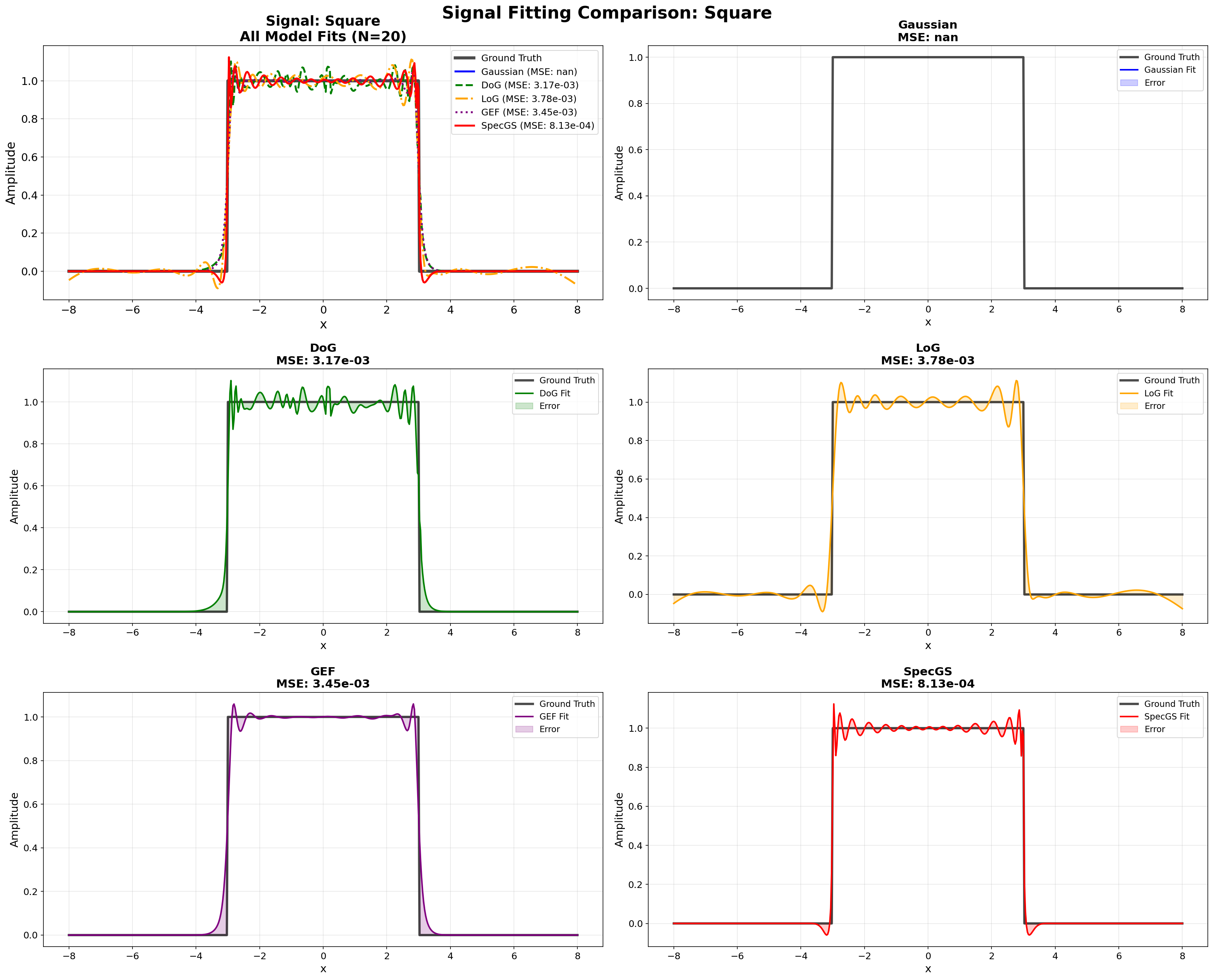}
\caption{Numerical simulation results of different mixture-based representations are presented, demonstrating fitting performance on
Square signals via MSE comparisons; NaN indicates fitting
failure.}
\label{fig:sup_signal5}
\end{figure*}

\begin{figure*}[t]
\centering
\includegraphics[width=\linewidth]{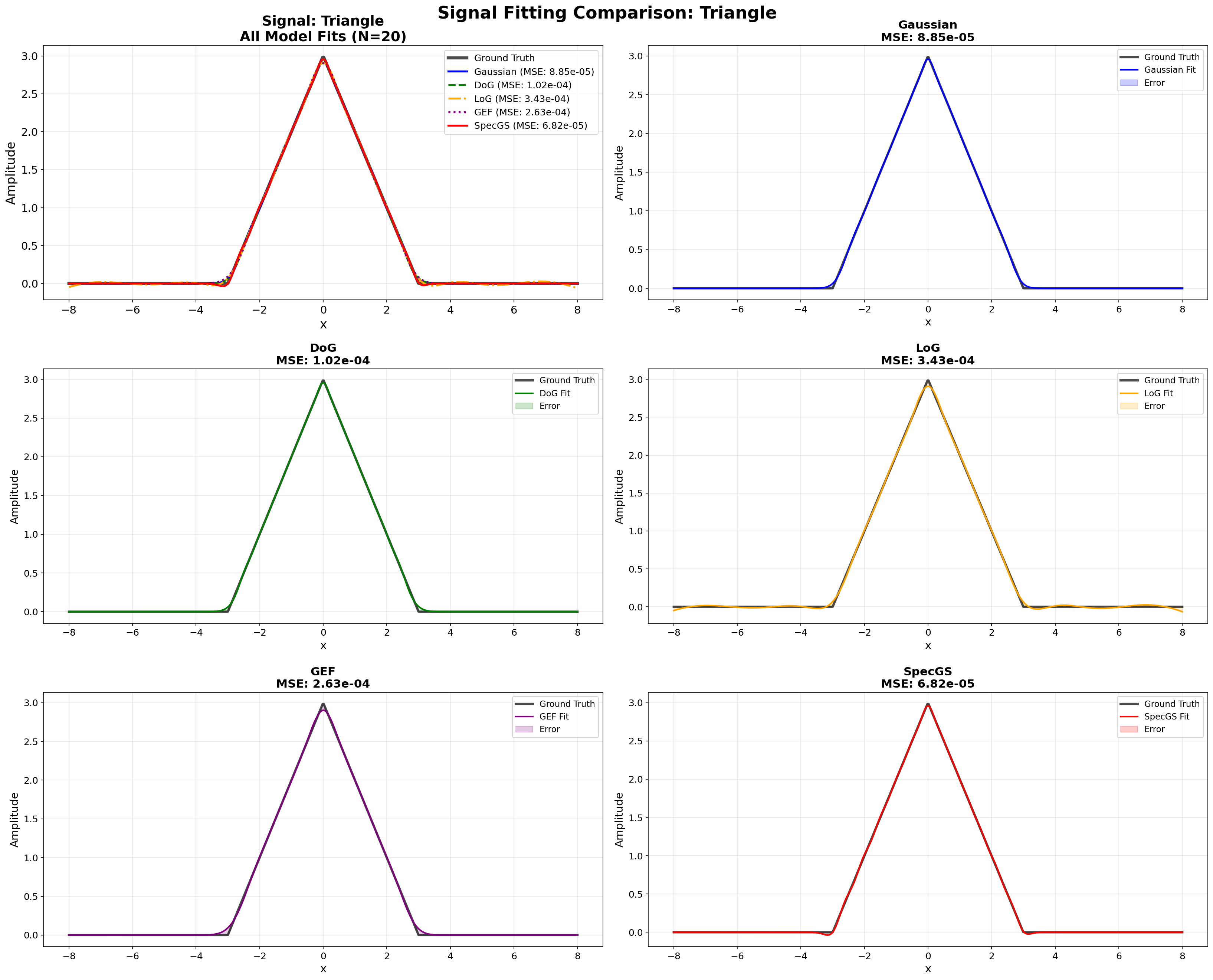}
\caption{Numerical simulation results of different mixture-based representations are presented, demonstrating fitting performance on
Triangle signals via MSE comparisons; NaN indicates fitting
failure.}
\label{fig:sup_signal6}
\end{figure*}

The complete numerical results are shown in
Figs.~\ref{fig:sup_signal},
\ref{fig:sup_signal1},
\ref{fig:sup_signal2},
\ref{fig:sup_signal3},
\ref{fig:sup_signal4},
\ref{fig:sup_signal5}, and
\ref{fig:sup_signal6}.

Across the evaluated targets, different basis families exhibit distinct
behavior depending on signal regularity.
For smooth signals, standard localized bases already provide strong
approximations, and the benefit of additional adaptive structure is
limited.
In contrast, signals containing discontinuities or oscillatory patterns
place substantially greater demand on a fixed component budget.

The square-wave example in
Fig.~\ref{fig:representation_efficiency_overhead}(a) illustrates this
behavior particularly clearly.
The SpecGS-inspired 1D representation uses three components while
achieving fitting error comparable to that of a six-component standard
Gaussian mixture.
Similar qualitative trends can be observed in several signals containing
sharp transitions or localized oscillations.

These observations motivate the capacity-allocation perspective adopted
by the full 3D SpecGS framework.
The 1D study shows that signal complexity is highly non-uniform and that
adaptive localized representations can use a limited component budget
more effectively in difficult regions.
In the actual 3D method, however, this principle is realized differently:
SpecGS retains standard Gaussian rendering primitives and uses
image-space DoG evidence to derive the Gaussian-level statistic $f_k$,
which regulates spatial support and prioritizes densification.

Therefore, the 1D experiments should be interpreted as controlled
empirical motivation for frequency-guided capacity allocation, rather
than as a reduced implementation or theoretical verification of the
complete 3D SpecGS pipeline.

\begin{figure*}[t]
\centering
\includegraphics[width=\linewidth]{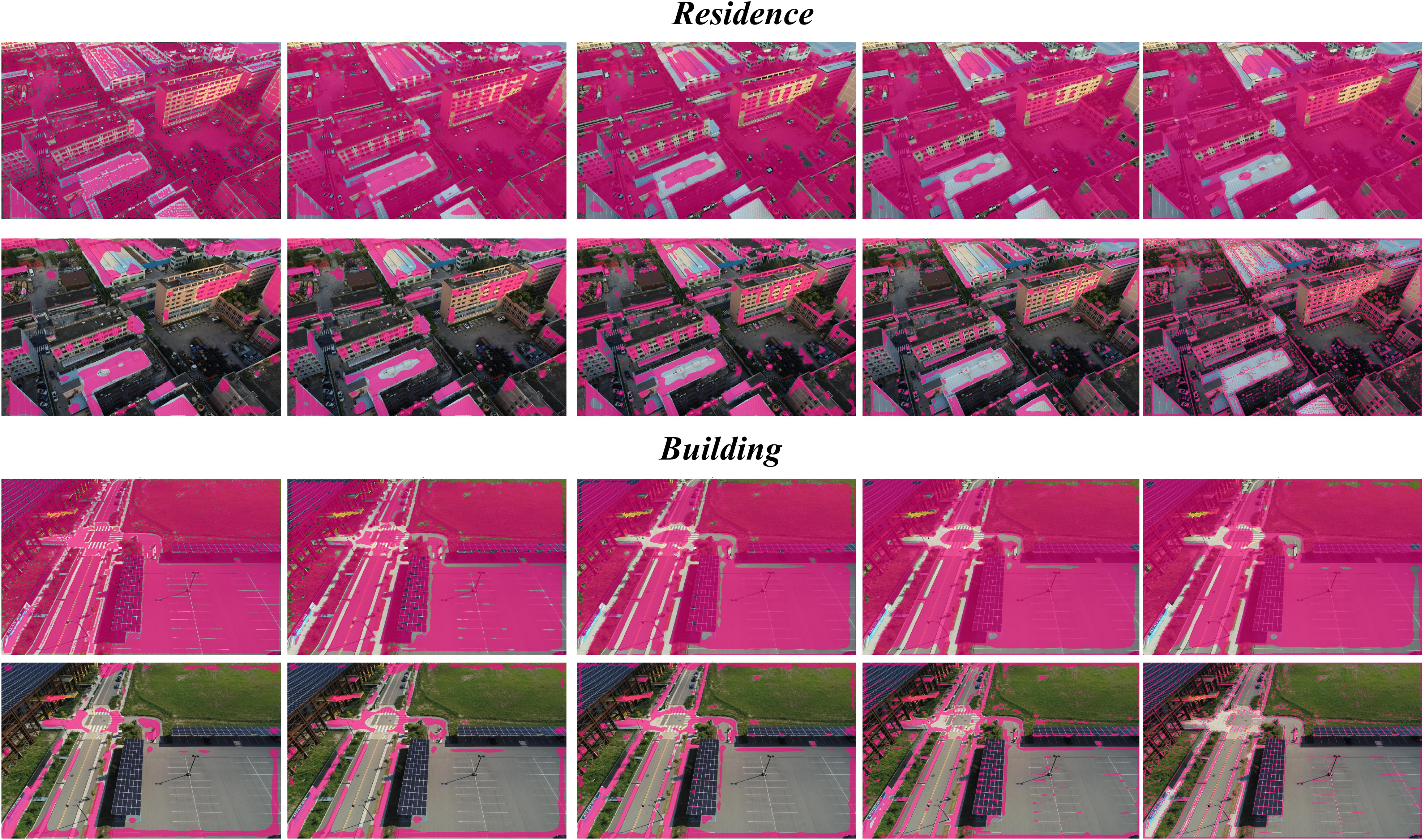}
\caption{
Visualization of the DoG-based frequency-guided supervision during
Stage~III. Highlighted regions indicate image locations receiving
stronger reconstruction weighting under the current DoG response,
including edges, boundaries, and fine-scale textures.
}
\label{fig:sup_freq1}
\end{figure*}

\begin{figure*}[t]
\centering
\includegraphics[width=\linewidth]{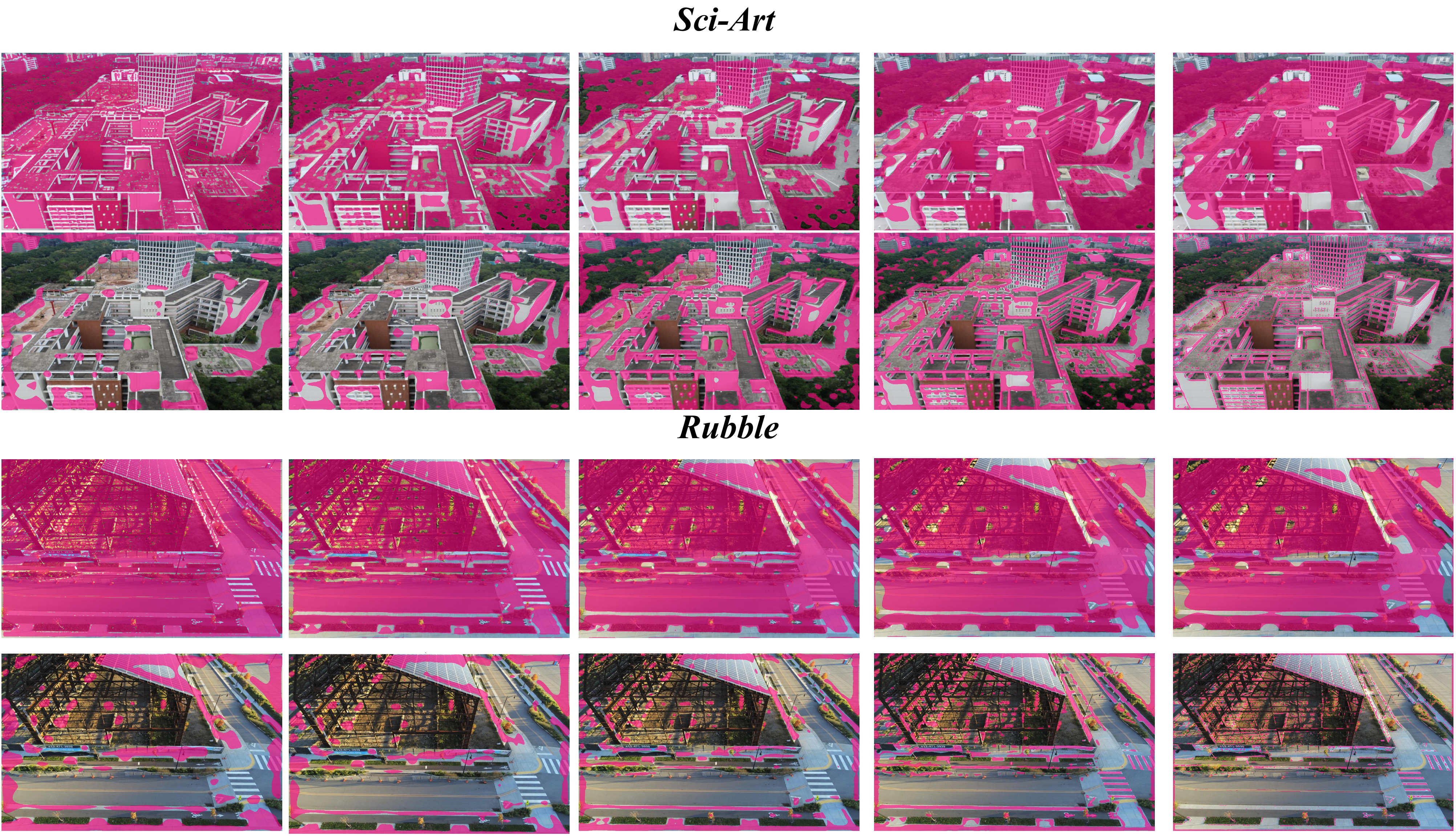}
\caption{
Visualization of the DoG-based frequency-guided supervision during
Stage~III. Highlighted regions indicate image locations receiving
stronger reconstruction weighting under the current DoG response,
including edges, boundaries, and fine-scale textures.
}
\label{fig:sup_freq2}
\end{figure*}

\section{Result Analysis and Discussion}
\label{sec:analysis}

We further analyze the mechanisms behind the observed improvements in
reconstruction quality, memory efficiency, and Gaussian count.
The key distinction of SpecGS is not an increase in the intrinsic
expressiveness of individual Gaussian primitives, but a more selective
allocation of representation capacity according to local high-frequency
demand.

\paragraph{Frequency-guided capacity allocation.}
Standard 3D Gaussian Splatting represents a scene using smooth,
spatially localized Gaussian primitives.
Regions containing sharp edges, fine textures, or repetitive structures
typically require denser primitive allocation to achieve accurate
reconstruction.
However, applying the same densification behavior across regions with
different levels of local complexity can introduce substantial redundancy.

SpecGS addresses this problem by estimating a Gaussian-level
high-frequency statistic $f_k$ from image-space DoG evidence.
Importantly, $f_k$ is not an optimizable frequency parameter and does
not alter the rendering primitive itself.
Instead, it conditions two complementary mechanisms.
First, the frequency-spatial regularization
$\mathcal{L}_{\mathrm{fs}}$ assigns stronger penalties to excessive
support expansion for Gaussians associated with larger $f_k$.
Second, the Gaussian-specific densification threshold
$\tau_k=\tau_g/(1+\eta f_k)$ decreases with $f_k$, giving such
Gaussians higher priority for additional representation capacity.

These two mechanisms operate on different aspects of the representation:
spatial-support regulation controls how existing Gaussians occupy space,
whereas frequency-guided densification controls where additional
Gaussians are introduced.
The subsequent primitive-generation procedure remains unchanged from
standard 3DGS; in particular, $f_k$ does not determine the displacement
or geometry of newly generated Gaussians.

\paragraph{Origin of the quality--efficiency trade-off.}
The reduction in Gaussian count should therefore be interpreted as a
consequence of improved capacity allocation rather than enhanced
per-primitive expressiveness.
In smooth or weakly varying regions, frequency evidence remains relatively
small, so SpecGS avoids assigning unnecessarily high densification
priority.
In regions with stronger local detail, larger frequency evidence both
discourages excessive support expansion and increases the likelihood of
densification.
As a result, representation capacity is preferentially directed toward
regions where additional Gaussians are more useful.

This interpretation is consistent with the ablation results in
Tab.~\ref{tab:ablation_core_modules}.
Removing frequency-guided densification substantially increases memory
consumption while degrading reconstruction quality, indicating that
frequency-conditioned allocation is important for controlling primitive
growth.
Removing frequency-spatial coupling also reduces reconstruction quality,
showing that support regulation provides a complementary role.
Furthermore, removing the bounded spatial-support mechanism causes memory
overflow, demonstrating the importance of maintaining stable control over
Gaussian spatial extent.

The bounded support parameterization also contributes to optimization
stability.
Because
$s_k=2\,\operatorname{sigm}(\gamma\beta_k)$
remains strictly positive and bounded, the additional multiplicative
support modulation introduced by $\beta_k$ cannot grow without limit.
At the same time, the hinge structure of
$\mathcal{L}_{\mathrm{fs}}$ only penalizes expansion when $s_k>1$.
Thus, stronger frequency evidence does not force a Gaussian to shrink
unconditionally; rather, it imposes stronger resistance to excessive
support expansion while leaving the final scale jointly determined by
the reconstruction objective and the standard Gaussian parameters.

\paragraph{Why SpecGS is frequency-guided.}
The frequency-aware characterization of SpecGS originates from the source
and use of the conditioning signal.
During Stage~III, a normalized DoG response extracts image-space evidence
around edges, boundaries, and fine-scale textures.
This evidence is aggregated according to the rendering contribution of
each visible Gaussian and accumulated through an EMA to form $f_k$.
The resulting statistic then conditions spatial-support regularization and
densification priority, while the same DoG map is also used to weight
high-frequency reconstruction residuals.

Therefore, frequency information in SpecGS serves as a guidance signal
for optimization and capacity allocation rather than as an additional
spectral parameter of the Gaussian primitive.
The frequency-domain analysis in Fig.~\ref{fig:supfourier} provides
complementary evidence at the reconstruction level: SpecGS preserves more
high-frequency scene content while reducing reconstruction error in the
corresponding frequency ranges.
These observations indicate more accurate recovery of fine-scale content,
but should not be interpreted as evidence of explicit spectral modulation
inside individual Gaussian primitives.

\paragraph{Interpretation of the 1D controlled study.}
The supplementary 1D experiments in
Figs.~\ref{fig:sup_signal},
\ref{fig:sup_signal1},
\ref{fig:sup_signal2},
\ref{fig:sup_signal3},
\ref{fig:sup_signal4},
\ref{fig:sup_signal5}, and
\ref{fig:sup_signal6}
provide controlled empirical motivation for the same broader principle.
They compare localized basis families under limited component budgets and
show that signals containing sharp transitions or oscillatory structure
place substantially different demands on representation capacity than
smooth signals.

The SpecGS-inspired basis used in these experiments is only a diagnostic
1D representation and is not the rendering primitive used by the full
3D method.
Accordingly, the 1D results should not be interpreted as demonstrating
that SpecGS obtains its gains through a more expressive frequency-modulated
Gaussian.
Instead, they motivate the central design choice of the 3D framework:
representation capacity should be adapted according to local signal
complexity rather than allocated uniformly.

In summary, SpecGS improves large-scale reconstruction by shifting the
focus from indiscriminate primitive growth to frequency-guided capacity
allocation.
Image-space high-frequency evidence determines where stronger support
regulation and higher densification priority are needed, while the
underlying Gaussian rendering formulation remains unchanged.
This allocation strategy enables a favorable balance between
reconstruction quality, Gaussian count, and memory consumption for
city-scale reconstruction on a single GPU.

\section{Limitation}
The Difference-of-Gaussian (DoG) mask used for frequency-guided supervision relies on spatial gradient statistics to emphasize high-frequency regions. In unstructured natural scenes including dynamic foliage, water ripples, or strong shadows, these high-frequency responses may be temporally inconsistent or spatially over-activated. This could potentially introduce misleading signals into the optimization. Since the resulting frequency statistic conditions support regulation
and densification priority during Stage~III, such non-structural
high-frequency responses may lead to unnecessary support regulation
or additional densification. This effect is limited in our targeted large-scale, predominantly static urban scenes where high-frequency content remains structure-aligned. Our coarse-to-fine scheduling with late-stage activation also partially mitigates instability. Extending SpecGS to dynamic or highly unstructured scenarios would nevertheless require additional regularization such as temporal consistency constraints, semantic-aware masking, or confidence-adaptive weighting. We leave this direction for future work.

\section{Broader Social Impacts}
\label{sec:impact}
This paper proposes a more memory-efficient and scalable representation for large-scale
3D scene reconstruction, with the primary goal of advancing the efficiency and
expressiveness of machine learning–based visual representations.
By reducing computational and memory requirements, this work may help lower the
hardware barriers for large-scale 3D reconstruction and neural rendering, potentially
making such techniques more accessible to a broader research and practitioner community.
We do not anticipate any significant negative societal or ethical impacts arising directly
from this work. The methods introduced are general-purpose and focus on improving
computational efficiency and representation quality, without targeting sensitive
application domains. As with many advances in machine learning, downstream applications
should be deployed responsibly in accordance with existing ethical guidelines.

\end{document}